\pdfoutput=1
\documentclass{article}
\PassOptionsToPackage{sort&compress}{natbib}
\PassOptionsToPackage{hyphens}{url}
\usepackage{amd}
\newcommand{\AMDlogo}{\includegraphics[height=0.28in]{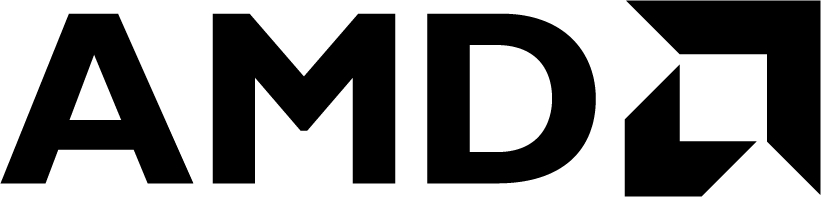}}

\usepackage{hyperref}
\usepackage{microtype}
\usepackage{float}
\usepackage{amsmath,amssymb}

\usepackage{booktabs}
\usepackage{multirow}
\usepackage{tikz}
\usetikzlibrary{arrows.meta,positioning,fit,calc}

\newcommand{\nSpecA}{15}
\newcommand{\nVarA}{435}

\newcommand{\tauMinA}{0.78}
\newcommand{\tauMaxA}{0.99}

\newcommand{\nSpecB}{15}

\newcommand{\tauMinB}{0.78}
\newcommand{\tauMaxB}{0.99}

\newcommand{\nGapB}{5}

\newcommand{\campSavedEditGemm}{10}
\newcommand{\campSavedEditNorm}{28}

\newcommand{\cOAnGain}{1.30}

\newcommand{\cOMoGain}{1.30}

\newcommand{\campPowerHeadline}{uses 33\% less energy per call than the speed-objective campaign's kernel at 11\% longer sustained time}
\newcommand{\eODecLibPct}{22}
\newcommand{\tODecLibX}{1.17}
\newcommand{\eOSpeedLibPct}{16}
\newcommand{\tOSpeedLibX}{1.30}

\newcommand{\edpOPowerPct}{26}
\newcommand{\eOPowerSpread}{16}

\newcommand{\tNormLibX}{3.6}
\newcommand{\eNormLibX}{3.0}

\newcommand{\pfDevPct}{2}

\newcommand{\regAgreeA}{13}
\newcommand{\regTotalA}{15}
\newcommand{\regAgreeB}{14}
\newcommand{\regTotalB}{15}
\newcommand{\bsCases}{99}
\newcommand{\bsBudgets}{396}
\newcommand{\bsFwViolPct}{45}
\newcommand{\bsFwViolA}{11}
\newcommand{\bsGainMedA}{1.02}

\newcommand{\bsGainMedB}{1.06}

\newcommand{\bsFwViolC}{49}
\newcommand{\bsGainMedC}{1.25}

\newcommand{\bsFwViolD}{100}
\newcommand{\bsGainMedD}{1.46}

\newcommand{\bsGainMed}{1.18}
\newcommand{\bsGainMax}{2.80}

\newcommand{\bsShiftMed}{1.01}
\newcommand{\bsSplitMed}{1.16}
\newcommand{\bsUniMed}{1.07}
\newcommand{\bsUniCapMed}{0.65}
\newcommand{\bsPlanVsUniMed}{1.03}
\newcommand{\bsPlanVsUniMax}{1.60}
\newcommand{\bsPlanVsUniWinPct}{69}

\newcommand{\bsPlanUniVsPlanMed}{0.98}
\newcommand{\bsPlanUniVsPlanMin}{0.70}

\newcommand{\bsCfgChangedPct}{25}

\newcommand{\bsDcapMed}{0.63}
\newcommand{\bsPcapMed}{0.65}
\newcommand{\bsDecodeLowerPct}{40}
\newcommand{\bsFreeGainMed}{1.26}
\newcommand{\bsFreeGpusMed}{1.50}
\newcommand{\bsKKpowMed}{1.11}

\newcommand{\bsKKspdMed}{1.09}

\newcommand{\bsTpjGainMed}{4}
\newcommand{\bsTpjCostMed}{9}

\newcommand{\bsTpdFreeGpusMed}{1.00}

\newcommand{\bsFwViolTpotPct}{79}
\newcommand{\bsKPowVsSpdFull}{-4}

\newcommand{\bsKPowVsSpdB}{+2}
\newcommand{\bsKPowVsSpdC}{+2}
\newcommand{\bsKPowVsSpdD}{+4}

\newcommand{\btRecipes}{30}
\newcommand{\btBudgets}{120}
\newcommand{\btGainMed}{1.02}
\newcommand{\btGainMax}{1.26}
\newcommand{\btFwInfeasPct}{37}
\newcommand{\btCfgSamePct}{100}
\newcommand{\btCapMedTa}{0.65}

\newcommand{\btCapMedFa}{0.86}

\newcommand{\btFwBeatsFewerPct}{79}

\newcommand{\rpspecfitRegretMed}{0.84}

\newcommand{\rpspecfitRegretFullMed}{1.00}
\newcommand{\rpspecfitRegretBudgetMed}{0.73}
\newcommand{\rpspecfitInfeasPct}{34}
\newcommand{\rpspecfitBelowBasePct}{59}

\newcommand{\plARateRatioMin}{0.56}
\newcommand{\plARateRatioMax}{1.79}

\newcommand{\plAPowErrMed}{3}
\newcommand{\plAPools}{15}

\newcommand{\plBPowErrMed}{16}

\newcommand{\cvGpuRuns}{78}
\newcommand{\cvGpuOutliers}{1}
\newcommand{\cvGpuRestTpsLoss}{1}

\newcommand{\extDellFitLo}{12}
\newcommand{\extDellFitHi}{25}

\newcommand{\rvPriorBelowMin}{56}
\newcommand{\rvPriorBelowMax}{61}

\newcommand{\rvLockMed}{0.97}

\newcommand{\rvHybridMed}{0.99}

\newcommand{\sensGainMin}{1.07}
\newcommand{\sensGainMax}{1.18}
\newcommand{\sensCapMove}{0.05}
\newcommand{\wlModels}{13}

\newcommand{\wlTaAnchModels}{9}

\newcommand{\wlTaAnchGainMed}{1.18}

\newcommand{\wlTaAnchMissPct}{51}
\newcommand{\wlTaAnchModelMin}{1.00}
\newcommand{\wlTaAnchModelMax}{1.35}
\newcommand{\wlFaAnchModels}{11}

\newcommand{\wlFaAnchGainMed}{1.05}

\newcommand{\wlFaAnchGainD}{1.76}
\newcommand{\wlFaAnchFwViolPct}{29}

\newcommand{\wlFaAnchMissPct}{38}

\newcommand{\wlTaMedMin}{1.05}
\newcommand{\wlTaMedMax}{1.31}

\newcommand{\wlFaMedMin}{1.00}
\newcommand{\wlFaMedMax}{1.40}
\newcommand{\wlFaNoGain}{3}

\newcommand{\wtTaN}{9}

\newcommand{\wtTaFitMape}{2.4}
\newcommand{\wtTaFitClkMape}{5.4}

\newcommand{\wtTaFitTokMape}{28}

\newcommand{\wtFaN}{9}

\newcommand{\wtFaFitMape}{9.2}
\newcommand{\wtFaFitClkMape}{8.6}

\newcommand{\wtFaFitTokMape}{17}

\newcommand{\wlpTaPools}{46}
\newcommand{\wlpTaModels}{7}
\newcommand{\wlpTaPowErrMed}{19}

\newcommand{\wlpTaRateModelMin}{0.37}
\newcommand{\wlpTaRateModelMax}{0.82}

\newcommand{\wlpFaPools}{44}
\newcommand{\wlpFaModels}{10}
\newcommand{\wlpFaPowErrMed}{17}

\newcommand{\wlpFaRateModelMin}{0.22}
\newcommand{\wlpFaRateModelMax}{0.93}

\newcommand{\alTenInfeasPct}{4}

\newcommand{\ltFitTpjSevenPct}{-12}

\newcommand{\ltRefitTpjSevenPct}{+13}

\newcommand{\ckCapsMet}{21}

\newcommand{\ckFitGemmClkErr}{19.8}
\newcommand{\ckFitGemmRateErr}{20.0}

\newcommand{\ckFitUnreach}{14}

\newcommand{\ckRefitGemmClkErr}{5.4}
\newcommand{\ckRefitGemmRateErr}{3.3}

\newcommand{\ckClkGemmRateErr}{3.0}

\newcommand{\ckLokoGemmClkErr}{2.8}
\newcommand{\ckLokoGemmRateErr}{2.3}

\newcommand{\csPrefSEffMax}{27}

\newcommand{\csDecSEffMax}{40}

\newcommand{\csFitErr}{22}

\newcommand{\csFitUnreach}{5}

\newcommand{\csPoints}{16}

\newcommand{\cpRows}{28}
\newcommand{\cpGainMed}{1.06}
\newcommand{\cpGainMax}{1.27}
\newcommand{\cpFwViolPct}{29}

\newcommand{\cpOneCapMin}{0.95}

\newcommand{\cpFitRegretMed}{0.91}
\newcommand{\cpFitRegretMin}{0.81}

\newcommand{\cpRefitRegretMed}{0.99}
\newcommand{\cpRefitRegretMin}{0.93}

\newcommand{\ckFitTrainClk}{5.0}

\newcommand{\ckRefitTrainClk}{6.9}
\newcommand{\clGemmLowClkErr}{2.7}

\newcommand{\clGemmTopClkErr}{14}

\newcommand{\clPrefErr}{1.8}

\newcommand{\clPrefCapMin}{0.40}
\newcommand{\clPrefCapMax}{0.85}

\newcommand{\clDecDeepErrMax}{3.0}

\newcommand{\clDecMildMidMin}{5}
\newcommand{\clDecMildMidMax}{7}

\newcommand{\clCtrKernFlopErr}{1.2}

\newcommand{\clCtrServeFlopErr}{3.5}

\newcommand{\mlHeld}{38}

\newcommand{\mlUnreach}{3}
\newcommand{\mlCopyErr}{2}

\newcommand{\mlUnreachMinCap}{0.50}

\newcommand{\mlCopyErrClk}{3}

\newcommand{\mlPoolErrOld}{6.0}

\newcommand{\mlPoolErr}{3.1}
\newcommand{\mlPoolErrMax}{6}

\newcommand{\mlDecMildErr}{5}

\newcommand{\mlPoolErrClk}{2.9}
\newcommand{\mlPoolErrMaxClk}{7}

\newcommand{\mlPlanRegretMedClk}{0.99}
\newcommand{\mlPlanRegretMinClk}{0.93}

\newcommand{\fwDpmBudget}{0.75}

\newcommand{\fwDpmDelayMax}{3}
\newcommand{\fwDpmDynOneMax}{1.01}
\newcommand{\fwDpmDynOneMin}{1.00}

\newcommand{\fwDpmNoneOver}{37}

\newcommand{\fwDpmStatOneMax}{0.95}
\newcommand{\fwDpmStatOneMin}{0.88}

\newcommand{\fwSurvRuns}{21}

\newcommand{\fwThmErrMax}{10}
\newcommand{\fwThmErrMean}{5.2}

\newcommand{\fwThmStateN}{7}

\newcommand{\fwTpPoints}{24}

\newcommand{\fwTpProjErrMean}{9.1}

\newcommand{\fwTpTraceErrMax}{17}
\newcommand{\fwTpTraceErrMean}{6.3}

\newcommand{\fwTrEightErrMean}{4.3}

\newcommand{\fwTrEightPowErrMean}{2.3}

\newcommand{\fwTrEightTraceErrMean}{6.5}

\newcommand{\fwTrThreeErrMean}{2.9}

\newcommand{\fwTrThreePowErrMean}{2.8}

\newcommand{\fwTrThreeTraceErrMean}{3.5}

\newcommand{\eeRunsAdv}{twice}
\newcommand{\eeCases}{six}
\newcommand{\eeSteps}{26}
\newcommand{\eeGainIA}{1.56}
\newcommand{\eeFwTpotIA}{20.1}

\newcommand{\eeFwEdgeKeep}{0.87}
\newcommand{\eeFwEdgeGain}{1.08}

\newcommand{\eeGainIB}{1.46}
\newcommand{\eeFwTpotIB}{22.2}

\newcommand{\eeFewerGpusIB}{four}
\newcommand{\eePlanNpIB}{two}
\newcommand{\eePlanNdIB}{four}

\newcommand{\eeGainIC}{1.29}

\newcommand{\eeGainCA}{1.07}

\newcommand{\eeGainCC}{1.76}

\newcommand{\eeFwFail}{four}
\newcommand{\eeGainN}{five}
\newcommand{\eeGainMin}{1.07}
\newcommand{\eeGainMax}{1.76}

\newcommand{\eeProMin}{1.07}
\newcommand{\eeProMax}{1.65}
\newcommand{\eePlanPowMin}{0.97}
\newcommand{\eePlanPowMax}{1.00}
\newcommand{\eeOneCapMin}{0.77}
\newcommand{\eeOneCapMax}{1.01}
\newcommand{\eeOneCapMed}{0.92}

\newcommand{\eePredN}{22}
\newcommand{\eePredErrMed}{4}

\newcommand{\eePredLowN}{19}
\newcommand{\eeTpotErrMed}{4}
\newcommand{\eeTpotErrMax}{11}
\newcommand{\eeTpotSlowN}{23}

\newcommand{\eeFwN}{six}

\newcommand{\eeSpreadMax}{1.4}

\newcommand{\eeFwOverPct}{2}

\newcommand{\eeSoakCoolDevMax}{2}

\newcommand{\eeSoakHotDevMax}{10}
\newcommand{\eeSoakPlanN}{three}

\newcommand{\erCases}{six}
\newcommand{\erSame}{five}

\newcommand{\mfPoolPoints}{20}

\newcommand{\mfPoolFitErr}{11}
\newcommand{\mfPoolFitErrMax}{52}
\newcommand{\mfPoolFitUnreach}{5}
\newcommand{\mfPoolRefitErr}{4}
\newcommand{\mfPoolRefitErrMax}{16}

\newcommand{\mfPoolClkUnreach}{6}

\newcommand{\mfTpTraceErrMild}{1.3}

\newcommand{\mfTpTraceErrMax}{44}

\newcommand{\mfBudN}{4}
\newcommand{\mfBudBestN}{3}
\newcommand{\mfBudFracA}{0.55}

\newcommand{\mfBudFracD}{0.30}

\newcommand{\mfPlanRows}{32}

\newcommand{\mfPlanFitRegretMed}{0.81}
\newcommand{\mfPlanFitMissPct}{16}

\newcommand{\mfPlanFitBelowPct}{47}
\newcommand{\mfPlanRefitRegretMed}{0.99}
\newcommand{\mfPlanRefitMissPct}{6}

\newcommand{\mfCbWl}{4}

\newcommand{\mfCbN}{12}
\newcommand{\mfCbBestN}{8}

\newcommand{\mfCbFracA}{0.70}

\newcommand{\mfCbVsFMaxA}{1.46}

\newcommand{\mfCbFracB}{0.55}

\newcommand{\mfCbVsFMinB}{1.27}

\newcommand{\mfCbFracC}{0.40}

\newcommand{\mfCbVsFMinC}{1.21}
\newcommand{\mfCbVsFMaxC}{1.26}
\newcommand{\mfCbVsUMinC}{1.09}
\newcommand{\mfCbVsUMaxC}{1.14}

\newcommand{\mfCbVsBestMinC}{0.92}
\newcommand{\mfCbVsBestMaxC}{0.94}

\newcommand{\mfCbVsFMin}{1.21}
\newcommand{\mfCbVsFMax}{1.46}

\newcommand{\mfSpRuns}{75}

\newcommand{\mfSpErr}{1.5}
\newcommand{\mfSpErrMax}{5.9}

\newcommand{\mfSpOldErrMax}{30}

\newcommand{\mfSpPlanAll}{16}
\newcommand{\mfSpPlanShort}{1.5}
\newcommand{\mfSpVsUMinC}{1.15}
\newcommand{\mfSpVsUMaxC}{1.24}

\newcommand{\cwTrN}{24}

\newcommand{\cwTrRateErr}{4.6}
\newcommand{\cwTrRateErrMax}{16}
\newcommand{\cwTrPowErr}{13}
\newcommand{\cwTrPowCalErr}{3.3}

\newcommand{\cwTrPropErr}{35}

\newcommand{\cwMnVsOneMean}{1.8}

\newcommand{\cwMnRdmaRateErr}{2.7}

\newcommand{\cwMnPipeRateErr}{4.4}

\newcommand{\cwMnBudGainHi}{1.20}
\newcommand{\cwMnBudGain}{1.02}

\newcommand{\cwMnPlanOver}{8}

\newcommand{\cwSvModels}{11}

\newcommand{\cwSvLeftOut}{3}

\newcommand{\cwSvLimPools}{11}
\newcommand{\cwSvLimRateErr}{5.5}
\newcommand{\cwSvLimRateErrMax}{16}
\newcommand{\cwSvLimPowErr}{8}
\newcommand{\cwSvLightPools}{8}
\newcommand{\cwSvLightRateErr}{14}

\newcommand{\cwSvLimPrefKeep}{0.74}

\newcommand{\cwSvLimDecKeep}{0.82}

\newcommand{\tlPlanPNineNineOkWord}{five}

\newcommand{\tlPlanPNineNineMax}{2.03}

\newcommand{\tpRows}{60}

\newcommand{\tpGainMeanMed}{1.14}
\newcommand{\tpGainTailMed}{1.11}
\newcommand{\tpKeepMed}{0.92}

\newcommand{\tpNaiveMed}{0.83}

\newcommand{\kernTaFitMape}{17.1}

\newcommand{\kernTaN}{18}

\newcommand{\kernTaSpecMape}{32.7}

\newcommand{\kernFaFitMape}{22.4}

\newcommand{\kernFaSpecMape}{24.0}

\newcommand{\serveTafitMape}{15.6}
\newcommand{\serveTafitSMape}{13.7}
\newcommand{\serveTamfuMape}{59.0}
\newcommand{\serveTaspecMape}{28.7}
\newcommand{\serveTatbpMape}{22.6}

\newcommand{\serveFaOracleDpMape}{8.9}

\newcommand{\serveFaOracleTpMape}{35.4}

\newcommand{\serveFafitMape}{23.9}
\newcommand{\serveFafitSMape}{20.1}
\newcommand{\serveFamfuMape}{46.3}
\newcommand{\serveFaspecMape}{18.0}
\newcommand{\serveFatbpMape}{87.4}

\newcommand{\stserveTafitppwdobjMed}{44.3}

\newcommand{\stserveTafitppwdperfMed}{-23.2}

\newcommand{\stserveTafitppwnodedobjMed}{19.4}

\newcommand{\stserveFafitppwdobjMed}{38.2}

\newcommand{\stserveFafitppwdperfMed}{-6.1}

\newcommand{\stserveFafitppwnodedobjMed}{23.9}

\newcommand{\sttrainTafitN}{14}

\newcommand{\sttrainTafitppwcapfracMed}{0.55}

\newcommand{\sttrainTafitppwdobjMed}{21.6}

\newcommand{\sttrainTafitppwdperfMed}{-30.4}

\newcommand{\sttrainTafitppwnodecapfracMed}{0.60}

\newcommand{\sttrainTafitppwnodedobjMed}{4.2}

\newcommand{\sttrainTaspecppwdobjMed}{36.4}

\newcommand{\sttrainFafitN}{16}

\newcommand{\sttrainFaspecppwdobjMed}{25.7}

\newcommand{\trainTaCapTokMape}{16.3}

\newcommand{\trainTaFitClkMape}{5.0}

\newcommand{\trainTaSpecClkMape}{42.4}

\newcommand{\trainTafitMape}{0.9}
\newcommand{\trainTamfuMape}{10.0}
\newcommand{\trainTaspecMape}{21.1}
\newcommand{\trainTatbpMape}{2.5}
\newcommand{\trainFaCapTokMape}{13.3}

\newcommand{\trainFaFitClkMape}{8.1}

\newcommand{\trainFaSpecClkMape}{27.6}

\newcommand{\trainFafitMape}{6.8}
\newcommand{\trainFamfuMape}{7.4}
\newcommand{\trainFaspecMape}{21.7}
\newcommand{\trainFatbpMape}{11.6}

\newcommand{\kf}{KernelForge}
\newcommand{\TBP}{P_{\mathrm{TBP}}}
\newcommand{\nw}[1]{\ifcase#1 zero\or one\or two\or three\or four\or five\or six\or seven\or eight\or nine\or ten\else#1\fi}

\amdkeywords{capacity planning, energy efficiency, GPU power management, kernel generation, LLM agents, LLM serving,
LLM training, performance projection, power budget, power capping}
\hypersetup{pdftitle={When Power Is the Limit: Power-Aware Planning for LLM Training and Serving on AMD Instinct GPUs}, pdfauthor={Anshu Raina, Rajesh Poornachandran, Yanyuan Qin, Kailash Gogineni, Ravi Gupta, Shiksha Patel, Peyman Razaghi, Lorri Rao, Yao Fu, Meena Arunachalam, Zhenyu Gu, Emad Barsoum}}

\begin{document}

\amdtitlerunning{When Power Is the Limit: Power-Aware Planning for LLM Training and Serving on AMD Instinct GPUs}

\amdtitle{When Power Is the Limit: Power-Aware Planning for\\ LLM Training and Serving on AMD Instinct GPUs}

\vspace*{-0.5\baselineskip}
{\centering\setlength{\parskip}{0pt}%
  {\bfseries
    Anshu Raina\textsuperscript{*}\qquad
    Rajesh Poornachandran\textsuperscript{*}\qquad
    Yanyuan Qin\qquad
    Kailash Gogineni\\[0.35em]
    Ravi Gupta\qquad
    Shiksha Patel\qquad
    Peyman Razaghi\qquad
    Lorri Rao\\[0.35em]
    Yao Fu\qquad
    Meena Arunachalam\qquad
    Zhenyu Gu\qquad
    Emad Barsoum\par}
  \vspace{0.75em}
  Advanced Micro Devices Inc. (AMD)\par
  \vspace{0.6em}
  {\small \textsuperscript{*}Equal contribution\qquad Correspondence to: \texttt{anshu.raina@amd.com}, \texttt{rajesh.poornachandran@amd.com}\par}
}
\vskip 0.15in

\begin{abstract}
Data centers often hold GPUs below their rated power to stay within rack and site power limits. Under such a cap,
the firmware lowers the GPU's clocks and workloads slow down. A serving stack tuned at full power can then miss its
latency targets, and capacity plans made at full power no longer hold. The out-of-the-box deployments under a power
budget are a uniform cap on every GPU or fewer GPUs at full power. This paper presents a power model that predicts
the speed and energy use of an LLM training or serving workload under a power cap. Its inputs are datasheet
specifications and live telemetry. A capacity planner built on the model takes a site's power budget and decides how
many GPUs to deploy, in which configuration and at which cap. For training, we measured its plans on a host of AMD
Instinct\texttrademark{} MI355X GPUs at 40--70\% of rated power. They ran \mfCbVsFMin--\mfCbVsFMax$\times$ as fast as
fewer GPUs at full power and, at 40\%, \mfCbVsUMinC--\mfCbVsUMaxC$\times$ as fast as the uniform cap. For serving,
the planner also splits the GPUs between prompt processing and token generation and caps each group separately. On
an eight-GPU MI325X host at 40--70\% of rated power, the uniform cap missed a latency target in \eeFwFail{} of
\eeCases{} cases. The plans, chosen before the capped runs, met the latency targets within the power budget in all
\eeCases. In \eeGainN{} of them, they served \eeGainMin--\eeGainMax$\times$ as many tokens per second as the better
out-of-the-box deployment. Across \bsBudgets{} projected cases with 64 GPUs, the median gain is \bsGainMed$\times$,
and \bsGainMedD$\times$ at 40\% of rated power. A kernel-generation agent uses the same model to decide whether a
kernel should be optimized for speed or energy. On MI355X, the energy-aware objective made a token-generation kernel
\tODecLibX$\times$ faster than the library and cut its energy per call by \eODecLibPct\%.
\end{abstract}

\section{Introduction}

LLM sites are provisioned in megawatts, and new grid connections take years. Many fleets get less power
than the sum of their GPUs' rated board power. Each GPU's firmware keeps board power at or below a limit by lowering
the clock. To fit a site budget, operators usually lower this limit by the same amount on every GPU and let the
firmware pick the clocks.

The performance cost of a uniform cap depends on what each GPU is doing. Training and prompt processing (prefill) are often compute-bound, so their execution time rises roughly in inverse proportion to the core clock when the cap constrains it. Token generation (decode) spends most of its time reading model weights and the key--value cache from memory, so the same reduction in core clock generally has a smaller effect on time per token. This difference can change which serving configuration and allocation of GPUs to prefill and decode work best under a power budget.

We measured this effect while serving Qwen3-8B on eight AMD Instinct\texttrademark{} MI325X GPUs, with a target time per output token (TPOT) of 20\,ms and a power budget equal to 55\% of the GPUs' combined rated board power. With a uniform 55\% cap, the configuration tuned at full power reached \eeFwTpotIB\,ms per token and missed the target. Running \eeFewerGpusIB{} GPUs at full power met it. Our plan, selected before the capped runs, assigned \eePlanNpIB{} GPUs to prefill at 70\% of rated board power and \eePlanNdIB{} to decode at 75\%. The plan stayed within the same budget, met the latency targets, and served \eeGainIB$\times$ as many tokens per second as the \eeFewerGpusIB{}-GPU deployment (\S\ref{sec:eval-e2e}).

Three lessons emerged as we used production tools to plan deployments under a fixed power budget. First, the
datasheet alone is not enough to plan with. A model with datasheet defaults expects caps to cost little, and its
plans do worse than an out-of-the-box deployment in \rpspecfitBelowBasePct\% of our budget cases (\S\ref{sec:eval-budget}).
Telemetry at the default limit fixes the power at that limit but not the response to a lower cap, and kernel runs
under lowered caps or clock limits fix it (\S\ref{sec:eval-lowcap}). Second, a cap is more than a lower core clock. A
capped MI325X also lowers its memory clock~\cite{hanindhito2025characterizing}, so at the same core clock a
clock-limited GEMM draws more power than a capped one. Where only clock limits can be set, limiting the memory and
fabric clocks as well stands in for a cap on compute-bound work and calibrates the model for memory-bound work. A cap
is also held only down to a floor that depends on the workload, and below the floor it has no effect. Third, the
telemetry reports what a planner needs. Its throttle counters~\cite{amdsmi}, read without root, tell whether power or
temperature limits a GPU and predict how a running workload responds to a cap (\S\ref{sec:eval-full}).

We built the prediction into the sizing and tuning tools of a production LLM software stack for AMD Instinct\texttrademark{} GPUs:
an open-source training projector and serving projector, their configuration-tuning agents, and
\kf{}~\cite{amd2026kernelforge}, an agent that rewrites the kernels that dominate the projected time. The model is built from
what an operator has at hand: the datasheet's board power, peak compute rates and memory bandwidth, and
GPU telemetry.

This paper makes the following key contributions. The first three are the shaded boxes in Figure~\ref{fig:loop}.
\begin{enumerate}
\item Board-power model and power-cap solver (\S\ref{sec:model}). The model uses hardware specifications and is calibrated with observed GPU telemetry. For a given training or serving workload, it predicts GPU clock speeds, throughput, and energy consumption under a power cap, both for individual GPUs and for groups that run in lockstep. It uses one effective memory-clock level per workload to account for the effect of power caps on memory frequency as well as core frequency.
\item Power-budget capacity planner (\S\ref{sec:planner}). Given a site power budget, the planner selects a deployment configuration to optimize tokens per joule or tokens per dollar. For serving, it determines the total GPU count, how many GPUs to allocate to prefill and decode, and the power cap for each pool. It also plans training deployments and can refine its predictions using measurements from running serving pools.
\item Power-aware kernel generation (\S\ref{sec:kernels}). The model gives \kf{} an estimated cost for an ideal implementation of each kernel and selects the optimization objective. At the power limit, \kf{} minimizes execution time. Below the limit, it minimizes the energy--delay product.
\item We evaluate kernel, training, and serving prediction accuracy on AMD Instinct\texttrademark{} MI325X and MI355X nodes and measure the performance of prefill and decode pools (\S\ref{sec:eval}). On MI325X, we lower GPU power caps to evaluate serving pools, training workloads, thermal limits, and a runtime power-cap controller. On MI355X, we measure training performance for deployment plans under power caps. We also benchmark an eight-GPU deployment against power-unaware policies.

The evaluation covers \cwTrN{} training recipes, \cwSvModels{} served models, four-node jobs under clock limits, \bsBudgets{} serving budget cases, and \btBudgets{} training budget cases. It also includes \nVarA{} kernel variants per GPU and eight live kernel campaigns.
\end{enumerate}

\section{Background}
\label{sec:bg}

\noindent\textbf{Power limits and regimes.}
AMD Instinct\texttrademark{} MI325X and MI355X GPUs (MI325X and MI355X below) have typical board power (TBP) limits of 1000\,W and 1400\,W~\cite{amdmi325x,amdmi355x}. When a workload
would exceed the limit, or a lower cap set by the operator, the firmware lowers the graphics clock and
voltage~\cite{steffen2025cdna4,hanindhito2025characterizing}. Dynamic power grows faster than the clock, and memory
and link power depend on the bytes moved. A kernel falls into one of
three regimes. A power-capped kernel would exceed the limit at full clock, so it runs at the limit; its time follows
the clock, and its energy is proportional to its time~\cite{liu2026joule,kim2026power}. A compute-bound kernel below
the limit runs at full clock. A memory-bound kernel's time depends on the bytes it moves, and the clock mostly affects
its power.

\begin{figure}[t]
\centering
\scalebox{1.5}{\begin{tikzpicture}[
  box/.style={draw, rounded corners=2pt, align=center, font=\fontsize{6}{7}\selectfont, minimum height=6.5mm, inner sep=2pt},
  arr/.style={-{Latex[length=1.6mm]}, thin}, lab/.style={font=\fontsize{6}{7}\selectfont, align=center}]
\node[box, minimum width=25mm] (proj) {Performance projection\\(training / serving)};
\node[box, minimum width=25mm, right=13mm of proj, fill=black!8] (pm) {\textbf{Power model}\\phases $\to$ W, clock};
\node[box, minimum width=25mm, below=5mm of pm, fill=black!8] (plan) {\textbf{Budget planner}\\config, split, caps, GPUs};
\node[box, minimum width=25mm, below=5mm of proj, fill=black!8] (guide) {\textbf{Kernel guidance}\\ceiling + power brief};
\node[box, minimum width=25mm, below=5mm of guide] (kf) {\kf{} loop\\agent $\to$ bench $\to$ keep};
\node[box, minimum width=25mm, below=5mm of plan] (dep) {Deployment\\under site budget};
\draw[arr] (proj) -- node[lab, above]{phases} (pm);
\draw[arr] (pm) -- node[lab, right]{pool points} (plan);
\draw[arr] (proj) -- node[lab, left]{dominant\\kernels} (guide);
\draw[arr] (pm.south west) -- node[lab, above, sloped]{regime} (guide.north east);
\draw[arr] (guide) -- node[lab, left]{objective,\\ceiling} (kf);
\draw[arr] (plan) -- (dep);
\draw[arr, dashed] (kf) -- node[lab, above]{time, power} (dep);
\draw[arr, dashed] (kf.west) -- ++(-3mm,0) |- node[lab, left, pos=0.25]{kept\\kernel} (proj.west);
\draw[arr, dashed] (dep.east) -- ++(3mm,0) |- node[lab, right, pos=0.25]{tele-\\metry} (pm.east);
\end{tikzpicture}}
\caption{The power-aware stack. Shaded boxes are new. Telemetry calibrates the model, and kept kernels go back
into the projection.}
\label{fig:loop}
\end{figure}
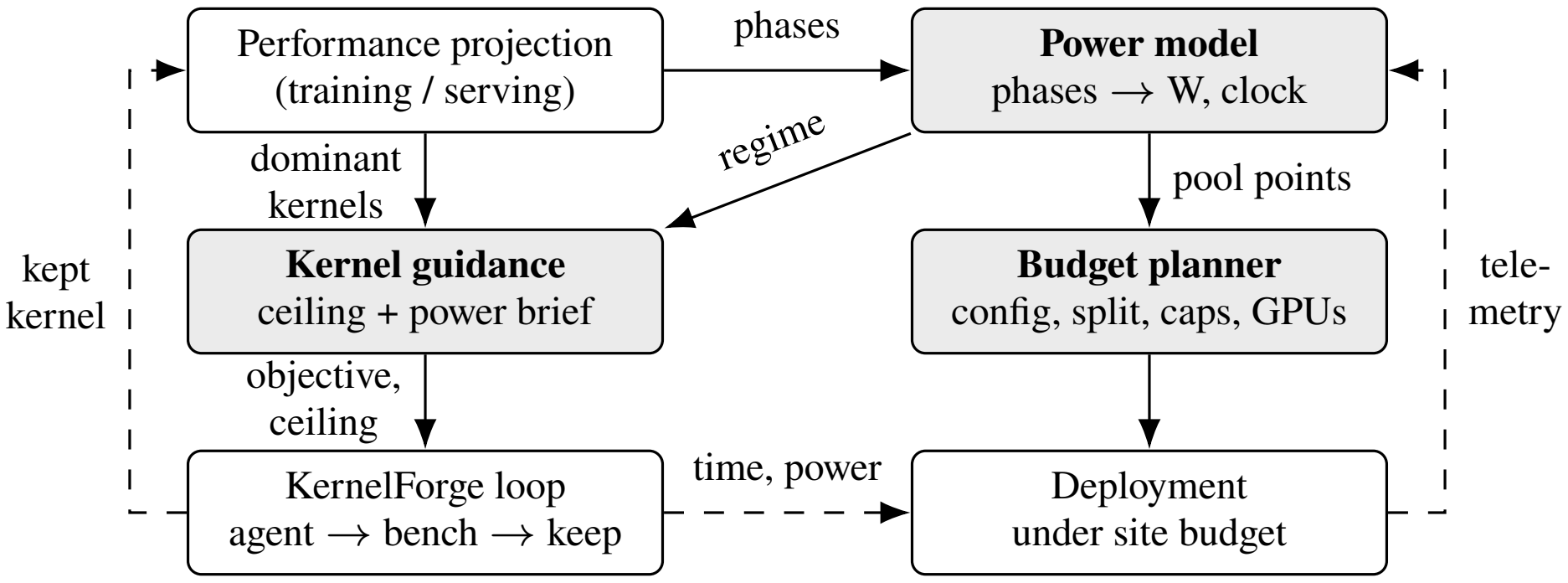

\noindent\textbf{The stack.}
In Figure~\ref{fig:loop}, the training projector benchmarks a model's layers on one GPU and models pipeline
schedules and multi-node communication analytically, within about 10\% of measured multi-node
throughput~\cite{primusproj}. The serving projector measures each distinct set of kernels once and reuses the
results for other deployments, with a median error of 8\% on time per output token~\cite{inferasim}. Both run
without a GPU in a simulation mode, have agents that search configurations, and attribute time to kernel calls. A
bridge turns the most expensive calls into tasks for \kf{}~\cite{amd2026kernelforge}, where an agent edits the kernel, a driver checks and
times it, and a statistical rule keeps a candidate only if its speedup exceeds the measurement noise. None of
these tools modeled power.

\noindent\textbf{What existing tools assume.}
In simulation mode, the projectors assume the peak clock or one calibrated clock. Power models in LLM simulators
assume that every busy GPU draws TBP or compute power from model FLOP utilization (MFU)
alone~\cite{vidurenergy}. Capacity planners assume a fixed power per GPU, and kernel agents time bursts on an idle GPU.

\section{A Phase-Level Board-Power Model}
\label{sec:model}

Every training recipe we ran was already throttling at the default limit, as dense matrix work on these GPUs
does~\cite{sander2025flops,hanindhito2025characterizing}. The model predicts that clock from a projection, and then
how throughput and energy move if the cap goes lower.

\noindent\textbf{Phases and activities.}
A projection divides one GPU's work into phases of known duration. Each phase has four activities between 0 and 1.
\emph{Busy} is the fraction of time the compute units run kernels. \emph{Matrix} is the achieved matrix FLOP/s over
the peak at the running clock. \emph{HBM} is the achieved memory bandwidth over the peak. \emph{Link} is the fraction
of time a scale-up or scale-out link moves data. All four come from FLOPs, bytes and phase time that the
projectors already compute. The clock sensitivity $\beta$ is the share of the phase whose time
scales with $1/f$. At relative clock $s=f/f_\mathrm{peak}$, a phase timed at clock $s_0$ takes
\begin{equation}
t(s) = t(s_0)\left(\beta\,s_0/s + 1-\beta\right).
\label{eq:stretch}
\end{equation}

\noindent\textbf{Board power.} For a phase at relative clock $s$,
\begin{equation}
P(s) = P_\mathrm{idle} + \phi\, g(s)\left(C_b\,u_b + C_m\,u_m\right) + \frac{C_h\,u_h + C_l\,u_l}{t(s)/t(s_0)},
\label{eq:power}
\end{equation}
with busy, matrix, HBM and link activities $u_b,u_m,u_h,u_l$. The clocked terms scale as $g(s)=s^\gamma$; one exponent
covers both the frequency and the voltage that goes with it. Dynamic power goes as $CV^2f$, so $\gamma=1$ if the
voltage stays fixed as the clock falls and $\gamma=3$ if the voltage falls in proportion to the clock. Voltage falls
with the clock but by less, so switching power alone puts $\gamma$ between 1 and 3. A profile may set a knee $s_k$, below which the voltage
no longer falls and $g(s)=s_k^{\gamma-1}s$. The memory and link terms are divided by the stretch,
because the same bytes move over a longer time. The factor $\phi$ is 1 by default. It scales the clocked power of a
phase when a kernel is replaced or when the phase is matched to a measurement (\S\ref{sec:planner}). The model has six
parameters per GPU ($P_\mathrm{idle}$, $\gamma$ and four coefficients), each set to a default or fitted to telemetry.

\noindent\textbf{Datasheet defaults.}
Without measurements, the profile takes TBP, peak clock and memory bandwidth from the datasheet~\cite{amdmi325x,amdmi355x} and assumes the rest.
Idle power is assumed to be $0.15\,\TBP$ and $\gamma$ 2.5, within these bounds. The other 85\% of TBP is split 20:55:20:5 among the busy, matrix, HBM and link
terms at a reference load (activities 1, 0.75, 0.5 and 0.5), a large GEMM that draws exactly TBP at peak clock. We
call this the \emph{spec} profile. These values are priors, and the fit replaces every term that telemetry determines.

\noindent\textbf{Solving under a cap.}
Given a cap (TBP by default), the solver finds, for each phase, the highest clock $s\in[s_\mathrm{min},s_0]$ ($s_\mathrm{min}=0.25$) at which
$P(s)\le P_\mathrm{cap}$. Power grows with $s$, so bisection finds it. We solve each phase separately because the
power limiter reacts faster than most phases last (\S\ref{sec:char}). A phase above the cap even at $s_\mathrm{min}$ is reported as out of range.

\noindent\textbf{Memory level.}
On MI325X the limiter also lowers the memory clock~\cite{hanindhito2025characterizing}, and memory-bound work
follows it in place of the core clock (\S\ref{sec:eval-lowcap}). A profile may describe this by one level
$\lambda\in[0,1]$ per workload, from the lowest memory setting to the top. The memory-bound share of a phase, $\mu=(1-\beta)\,u_h$, then runs at speed
$v(\lambda)=v_0+(1-v_0)\lambda$, and the board draws less, where $P(s)$ is Equation~(\ref{eq:power}) with the new
stretch $t(s,\lambda)/t(s_0)$:
\begin{align}
t(s,\lambda) &= t(s_0)\left(\beta\,s_0/s + \mu/v(\lambda) + 1-\beta-\mu\right), \label{eq:memt}\\
P(s,\lambda) &= P(s) - (1-\lambda)\Big(D_0 + D_b u_b + \frac{D_h C_h u_h}{t(s,\lambda)/t(s_0)}\Big). \label{eq:memp}
\end{align}
While the limiter binds at a cap of $q$ times TBP, the model gives a workload with mean HBM activity $\bar u_h$ the level
$\lambda=\min(1,\bar u_h/u_\mathrm{ref})\cdot\min(1,\max(0,(q-q_0)/(1-q_0)))$, or less if the cap cannot be held
otherwise. In the model, memory-bound work gives the level up as the cap falls to $q_0$, and compute-bound work at once,
which frees watts for its core clock. $v_0$ and the three $D$ come from runs with the memory and fabric clock limits set low,
$u_\mathrm{ref}$ from limited workloads at the default limit, and $q_0$ from capped runs (0.5 without them).

\noindent\textbf{GPU-to-GPU variation and temperature.}
GPUs of one type differ in the power they draw at a given clock and in how well they are cooled. For GPU $g$, a
factor $\kappa_g$ scales the clocked terms of Equation~(\ref{eq:power}) and an offset $\delta_g$ is added, and its
average power is bounded by what its cooling removes at the temperature limit $T_\mathrm{lim}$:
\begin{equation}
P_g(s)=P(s)\big|_{\phi\to\kappa_g\phi}+\delta_g,\qquad
\bar P_g\le P^\mathrm{thm}_g=P^{0}_g+\frac{T_\mathrm{lim}-T^{0}_g}{R_g}.
\label{eq:pergpu}
\end{equation}
$R_g$ is the temperature rise per watt between two operating points, such as idle ($P^0_g$, $T^0_g$) and a run under
a lowered cap. The solver gives each GPU its own clock under $\min(P_\mathrm{cap},P^\mathrm{thm}_g)$. Independent
replicas add their rates. A synchronous group (a data-parallel training job, a tensor-parallel replica) advances at
the pace of its slowest GPU, $t=\max_g t_g$, and the others wait at low power. $\kappa_g$ comes from the clock a GPU
holds at the default limit and $\delta_g$ from its idle power. The throttle counters~\cite{amdsmi} give the share of time a GPU spent at the power limit and at each temperature
limit, and so tell which bound was active.

\noindent\textbf{What the model leaves out.} One exponent and one knee cover frequency and voltage, and the memory
level is one number per workload. The thermal bound is static, and the model ignores leakage, heat from
neighboring GPUs, limiter transients and concurrent kernels within a phase.

\noindent\textbf{Telemetry fit.}
For fixed $\gamma$ and $s_k$, Equation~(\ref{eq:power}) is linear in $P_\mathrm{idle}$ and the four coefficients. The fit
solves a non-negative least-squares problem for each knee and each $\gamma$ on a grid from 1 to 4. The grid is wider
than the range for switching power, because the one exponent stands for all power that follows the clock. Telemetry (amd-smi~\cite{amdsmi}) reports power,
clock and activity but has no matrix counter. Each run therefore brings its log, its load window and the FLOP/s and
bytes/s it achieved, which give the matrix and HBM activity of every sample, and campaigns weigh equally. Coefficients the data cannot determine keep their defaults. Only kernels that keep the GPU busy at low matrix activity (copies, thin GEMMs) separate
the busy term from the matrix term; without them, only their sum is known. A profiler's matrix-instruction
counters agree with the computed FLOPs within \clCtrKernFlopErr\% for GEMM kernels and \clCtrServeFlopErr\% for
served prefill and decode. At a single power limit every
throttled kernel draws the same power, which fixes the power at that limit but not $\gamma$; kernel runs under lowered caps or clock limits fix it, and
the knee if they reach below it (\S\ref{sec:eval-lowcap}). The fitted profile
(\emph{fit}) is a YAML file loaded at run time; the code holds no measured value.

\noindent\textbf{Training and serving.}
The training projector's iteration becomes five phases: matrix compute, vector compute, exposed communication, the
memory-bound optimizer step and the pipeline bubble. A recorder wraps the GEMM and attention simulators and sums
FLOPs, bytes and roofline time, which give the matrix phase's activities and $\beta$. A serving GPU runs a steady mix
of work, which we express as 1\,s of each pool's time: prefill (wide GEMMs, sensitive to the clock), decode
(weight and KV-cache reads, less sensitive), exposed collectives and idle time, each with its own activities. Under
open-loop load, the busy fraction comes from the serving projector's discrete-event simulator.

\section{Planning Under a Power Budget}
\label{sec:planner}

A site with a budget of $B$ watts of IT power has to decide how many GPUs to run, in what configuration, and at
what cap. The planner answers this for serving with separate prefill and decode
pools~\cite{zhong2024distserve,patel2024splitwise}, and for training.

\noindent\textbf{Pool points.}
A pool point $\pi=(c, n, P, r, \ell, p_\mathrm{busy})$ describes one pool configuration $c$ on $n$ GPUs per replica at
per-GPU cap $P$. For prefill, $c$ is the tensor parallelism; for decode, it is the tensor parallelism and the batch size.
$r$ is the rate of one fully busy replica (prompt tokens/s for prefill, output tokens/s for decode). $\ell$ is its
latency (prefill time per request, decode time per output token). $p_\mathrm{busy}$ is its power per GPU. For each
configuration at peak clock, the serving projector gives prefill throughput and latency, decode step time and
concurrency. The power model solves the pool's 1\,s phase mix at every cap and gives the slowdown $\sigma(P)$,
so $r(P)=r/\sigma(P)$ and $\ell(P)=\ell\,\sigma(P)$. One projection per configuration and one power solve per cap
give all points.

\noindent\textbf{Evaluating a deployment.}
With $N_p$ prefill and $N_d$ decode replicas and input and output lengths $I$ and $O$, the goodput (output tokens per
second served within the latency targets) is
\begin{gather}
G = \min\!\left(N_d\,r_d,\; N_p\,r_p\,u^\ast\,O/I\right),\label{eq:goodput}\\
u^\ast=\min\!\left(\frac{2\rho}{1+2\rho},\,0.9\right),\qquad \rho=\frac{T_\mathrm{TTFT}}{\ell_p}-1,\nonumber
\end{gather}
where $u^\ast$ is the highest prefill utilization at which the mean time to first token (TTFT) of an M/D/1 queue
meets its target. A percentile target needs a tail-aware bound~\cite{liu2026sara}, which changes only $u^\ast$ (\S\ref{sec:eval-budget}). A
deployment is feasible if $\ell_d$ meets the time-per-output-token (TPOT) target and its
\emph{provisioned} IT power, with every GPU at its cap, fits the budget:
$P_\mathrm{IT}(N_pn_p@P_p,\,N_dn_d@P_d)\le B$. $P_\mathrm{IT}$ packs GPUs into eight-GPU nodes and adds, per node, two
360\,W CPUs, 800\,W for the rest of the host and nine 25\,W NICs, divided by a power-supply efficiency
of 0.94, plus 1500\,W per 64-port switch; a site replaces these placeholders. We provision a pool at its cap because the firmware keeps the GPU below it. If the model says that a pool exceeds a cap even at its lowest clock, we provision it at the power
it then draws. Energy uses the running power (prefill at utilization $u$, decode fully busy). Tokens
per joule divides $G$ by the running IT power, and tokens per dollar uses a cost model of GPU-hours, electricity and
PUE; the tools contain no prices.

\noindent\textbf{Search.}
The planner tries every pair of a prefill and a decode pool point, that is, every combination of configurations and
caps for the two pools. For a pair, let $N_d^{\max}(N_p)$ be the largest decode pool that fits in the budget and the
fleet next to $N_p$ prefill replicas. In Equation~(\ref{eq:goodput}), the decode term $N_d^{\max}(N_p)\,r_d$ falls as
$N_p$ grows and the prefill term rises, so the best $N_p$ is where they cross, and binary search finds it. For tokens per joule or per dollar, the planner also scores smaller
deployments, since the best rate per watt or per dollar may not use the whole budget. On ties, it picks the deployment
with more provisioned power, so it does not lower a cap only because the model predicts that the cap costs nothing.
Caps run from 300\,W (MI325X) or 400\,W (MI355X) to TBP in 50\,W steps, plus the uniform cap that fits the budget.

\noindent\textbf{Power-unaware baselines and levers.}
The \emph{firmware cap} baseline takes the deployment that the throughput tuner picks at TBP for the whole fleet. It
then applies the highest uniform cap that fits the budget, and the power model gives each pool's throttled rate and
latency. It fails if a pool misses a latency target or cannot be held under that cap. The \emph{fewer GPUs} baseline uses the same tuner at TBP and deploys as many replicas as the budget allows.
We add one decision at a time. \emph{Shift} keeps the firmware deployment and sets a
separate cap for each pool. \emph{Split} also chooses the replica counts. The \emph{plan} also chooses the
configurations. The plan can also pick the uniform cap, so it is never worse than the firmware deployment.

\noindent\textbf{Training.}
A synchronous training job runs every GPU at the same cap, because one slow GPU stalls the others. The planner
chooses the configuration $c$, the number of nodes $N$ and the cap $P$ that maximize $N\,r(c,P)$ subject to
$P_\mathrm{IT}(N@P)\le B$. The per-GPU rates $r(c,P)$ come from the training tuner's cap sweep, and the global batch
grows with $N$. The firmware baseline runs the full fleet at the uniform cap that fits the budget. We skip it when the
model cannot project that cap. Without a site budget, the tuning agents score each configuration at a list of caps from one projection and rank
them by throughput, tokens per joule and tokens per dollar.

\noindent\textbf{Kernels and measurements in the plan.}
We measure each kernel that \kf{} generates against the library kernel it replaces. This gives a time ratio $\tau$
and a ratio of dynamic power above idle, $\phi=(P_\mathrm{new}-P_\mathrm{idle})/(P_\mathrm{old}-P_\mathrm{idle})$. The
planner separates the part of the phase that the kernel covers, scales its time by $\tau$ and its clocked power by
$\phi$ in Equation~(\ref{eq:power}), and solves again. A kernel that is faster but draws more power can therefore lose
its advantage under a tight budget. The same mechanism corrects the model with a measured pool; we call this
\emph{anchoring}. Given a pool's measured rate and board power at the default limit, the planner replaces the
projected rate with the measured one and finds the $\phi$ at which the model reproduces the measured power, or the
measured clock if the pool runs at the limit. The model then predicts only how the pool responds to lower caps.

\section{Power-Aware Kernel Generation}
\label{sec:kernels}

The same model guides \kf{} through two documents computed from the per-call work that the projection already uses.

\noindent\textbf{Per-case characteristics.}
A kernel has several cases, one per value of the dimension that varies (for example, the batch size), each weighted by
its call count in the deployment. For a case with $F$ FLOPs and $Q$ bytes, the model computes compute and memory
times at the datasheet's peak rates, $t^{c}=F/R_{\mathrm{peak}}$ and $t^{m}=Q/W_{\mathrm{HBM}}$, and
$t=\max(t^{c},t^{m})+t_{\mathrm{fix}}$. It treats the case as
a phase with matrix activity $t^{c}/t$ and memory activity $t^{m}/t$, which gives the power at full clock, the clock
fraction under the limit, sustained time and energy.

\noindent\textbf{Objective, brief and ceiling.} A case is power-capped if its full-clock power is at least
$0.9\,\TBP$ or its clock fraction is below 0.995. If
the capped cases account for at least half of the deployed time, the objective is \emph{sustained time}. Otherwise it
is the \emph{energy--delay product} (EDP), the safer default, because at the limit it ranks variants as time does.
The \emph{power brief} gives \kf{} the objective and each case's regime and adds advice to the agent's prompt: for
capped cases, remove work and data movement rather than add power-hungry parallelism; for memory-bound cases,
minimize bytes. The \emph{model ceiling} lists, for each case, the cost of an ideal kernel in the units of the
objective. For objectives other than burst time, the driver adds a sustained measurement that replays each case
back to back on rotating copies of the inputs while
reading the GPU's energy counter. The keep rule still compares confidence bounds of paired ratios, for energy as for time, so neither document can make the loop accept a slower or costlier kernel.

\section{Methodology}
\label{sec:method}

\noindent\textbf{Platforms.} Our nodes have eight GPUs and run ROCm\texttrademark{}~7 software. Each node is equipped with either AMD Instinct\texttrademark{} MI325X GPUs (256\,GB HBM3E, 1000\,W typical board power, 6.0\,TB/s memory bandwidth) or MI355X GPUs (288\,GB HBM3E, 1400\,W typical board power, 8.0\,TB/s memory bandwidth). Shared cluster nodes operate at their default power limits because cluster users lack permission to change them. On a separate MI325X host, we used driver controls~\cite{amdsmi} to lower power caps or impose clock limits on up to eight GPUs, then restored the default settings (\S\ref{sec:eval-lowcap}, \S\ref{sec:eval-full}, \S\ref{sec:eval-e2e}). The four rear GPUs on this host run warmer than the four front GPUs. We followed the same procedure on a separate MI355X host and applied clock limits to four reserved MI325X cluster nodes connected by an RDMA fabric (\S\ref{sec:eval-more}).

As an external check, an MLPerf Inference submission reported a 16--18\% decrease in Llama 2 70B throughput when the MI355X power cap was reduced from 1400\,W to 1000\,W~\cite{dell2026mlperf}. Under the same cap reduction, our fitted Llama 70B profile predicts a \extDellFitLo--\extDellFitHi\% decrease. We sample telemetry, including throttle counters, every 20\,ms on each GPU using amd-smi without root privileges. The prediction model uses the base clock and memory bandwidth measured in a calibration run on the deployed GPU.

\noindent\textbf{Validation workloads.} The kernel suite includes BF16 and FP8 GEMMs with square matrix sizes from $2048\times2048$ to $16384\times16384$, decode-like GEMMs, memory copies, mixed GEMM and copy workloads, and idle runs. Each of the \kernTaN{} workloads runs for 30\,seconds on every GPU. The first training suite includes 11 Megatron-LM recipes per GPU, covering Qwen3 dense models from 4B to 32B and the Qwen3-30B-A3B mixture-of-experts model in BF16 and FP8. The second suite follows the training projector evaluation~\cite{primusproj} and includes Llama 3.1 8B and 70B in BF16 and FP8, Mixtral-8x22B, DeepSeek-V2, DeepSeek-V3, and Qwen3-235B-A22B. For mixture-of-experts recipes that span multiple nodes, we run one pipeline stage on a single node. The serving suite includes 13 vLLM runs per GPU with Qwen3-8B, Qwen3-32B, and Qwen3-30B-A3B. It covers closed-loop concurrency sweeps, prefill-heavy and decode-heavy request mixes, and open-loop Poisson arrivals. We generate each prediction in simulation mode before executing the target run. Fit calibrates the model on kernel measurements and holds out the target kernel when predicting kernel performance. Fit+S additionally incorporates serving measurements and holds out the target serving run. The MFU baseline relies on model FLOP utilization measured during the target run.

\noindent\textbf{Pool measurements.} On both GPUs we ran vLLM pools that do only prefill (output length 1; input 1k
or 8k tokens) and pools that mostly decode (input 128 and output 2048 tokens, or each scenario's lengths; batch 16--256
per replica). The models are Qwen3-8B (TP1, eight replicas), Qwen3-32B (TP2 and TP8) and Qwen3-30B-A3B (TP8).

A second campaign measures one configuration of each model with which the serving projector was
evaluated~\cite{inferasim} (Table~\ref{tab:models}): an 8k-token prefill pool and decode pools at batch 16--256
with the scenarios' lengths. We average power over the time in which the
engine's token counter increases, minus 5\,s at each end (0.7--12 minutes).

\noindent\textbf{Planning studies.} Per-GPU cap tuning covers \sttrainTafitN{} (MI325X) and \sttrainFafitN{} (MI355X)
training recipes and six serving models under four scenarios, with caps from 40\% of TBP to 100\% of TBP in 50\,W steps. Site
budgets apply to a 64-GPU fleet of either GPU serving one of \wlModels{} models (Table~\ref{tab:models}):
Llama-3.1-8B and 70B, Qwen3-32B and 30B-A3B, and nine models from the serving projector's
evaluation~\cite{inferasim}, from Qwen3-14B to the 1.5\,TB Kimi-K3, in the precision of their public checkpoints.

There are four scenarios: chat (1k input and 1k output tokens, TTFT 2\,s, TPOT 50\,ms), prefill-heavy (8k/1k, TTFT 4\,s),
decode-heavy (256/4k) and interactive (1k/512, TTFT 0.5\,s, TPOT 20\,ms). Tensor parallelism ranges over 1--8, decode
batch over 8--512, and budgets are 100, 85, 70, 55 and 40\% of the fleet's nameplate IT power. We exclude combinations
whose targets no configuration meets (interactive Llama-3.1-70B and Kimi-K3; prefill-heavy Kimi-K3 on MI325X), which
leaves \bsCases{} cases. Training budgets
reuse the tuner's cap sweeps of the same \btRecipes{} recipe--GPU combinations, including the multi-node Mixtral,
DeepSeek and Qwen3-235B recipes. Unless stated otherwise, planning uses the fitted profile on MI355X and, on MI325X,
the refit of \S\ref{sec:eval-lowcap}, which has the memory level and the knee. Prices are illustrative: \$2/GPU-h, \$0.10/kWh and PUE 1.3.

\noindent\textbf{Measured deployment.} On the capped host, each of the eight GPUs runs one vLLM server with Qwen3-8B,
and we emulate separate prefill and decode pools. Prefill servers answer fresh 1024-token prompts with one output
token. Each decode client repeats one fixed prompt, which the server's prefix cache holds (98\% of prompt tokens
hit), so the decode GPUs generate at their batch with a full context and process no prompts. The budget is a fraction of the eight GPUs' rated power, checked
against their measured power.

For each deployment we set the caps, keep the decode pool at its batch, and send
the prefill pool a Poisson stream of prompts for 40\,s after warm-up, at the lower of the rate that the decode pool
absorbs and 0.9 of the prefill pool's saturated rate. Goodput is the smaller of the decode pool's token
rate and the prompt rate times the output length, counted only if the mean TTFT and the mean time between tokens
meet the targets. The pool with the higher cap gets the cooler GPUs.

\noindent\textbf{Kernel studies.} A harness runs one variant per GPU on all eight GPUs at once: a burst
measurement (warm-up, then 30 timed graph replays on an idle GPU), then 6\,s of continuous replay
while sampling the energy counter, power and clock, of which it discards the first 2\,s. The shapes are
those of a dense 8B-class model: training GEMMs at 16k tokens (BF16, FP8), decode GEMMs ($m{=}64, 256$), RMSNorm and
attention. Each shape has 28 Triton configurations and the library kernel.

\section{Evaluation}
\label{sec:eval}

\subsection{Power-model accuracy}
\label{sec:eval-model}

\begin{table}[H]
\caption{Board-power and clock prediction error (MAPE, \%) on held-out runs. TBP: constant board power; MFU: the MFU
law with measured MFU; spec: datasheet defaults; fit: fitted on kernels only; fit+S: also fitted on the other serving
runs.}
\label{tab:val}
\centering
\small
\setlength{\tabcolsep}{3.5pt}
\begin{tabular}{@{}llrrrrr@{}}
\toprule
& & TBP & MFU & spec & fit & fit+S \\
\midrule
MI325X & train power & \trainTatbpMape & \trainTamfuMape & \trainTaspecMape & \trainTafitMape & -- \\
       & train clock & -- & -- & \trainTaSpecClkMape & \trainTaFitClkMape & -- \\
       & serve power & \serveTatbpMape & \serveTamfuMape & \serveTaspecMape & \serveTafitMape & \serveTafitSMape \\
MI355X & train power & \trainFatbpMape & \trainFamfuMape & \trainFaspecMape & \trainFafitMape & -- \\
       & train clock & -- & -- & \trainFaSpecClkMape & \trainFaFitClkMape & -- \\
       & serve power & \serveFatbpMape & \serveFamfuMape & \serveFaspecMape & \serveFafitMape & \serveFafitSMape \\
\bottomrule
\end{tabular}
\end{table}

\noindent\textbf{Kernels.} The \kernTaN{} kernels per GPU range from idle to the limit. The datasheet profile has a
mean absolute percentage error (MAPE) of \kernTaSpecMape\% and \kernFaSpecMape\% on MI325X and MI355X. Fitted
without the predicted kernel, the model has \kernTaFitMape\% and \kernFaFitMape\%.

\noindent\textbf{Training.} Every recipe throttles on both GPUs. Fitted on kernels only, the model predicts training
power to within \trainFafitMape\% on both GPUs (Table~\ref{tab:val}). The sustained-clock error is
\trainTaFitClkMape\% on MI325X and \trainFaFitClkMape\% on MI355X. The datasheet profile misses power by
\trainTaspecMape--\trainFaspecMape\% and the clock by more (Table~\ref{tab:val}). Planning needs the clock, because
the clock sets throughput, and a projector that assumes the peak clock overestimates it. With the clock the fitted
model predicts under the limit, the throughput error is \trainTaCapTokMape\% on MI325X and \trainFaCapTokMape\% on
MI355X.

\noindent\textbf{Other model families.} On the second training set (\nw{\wtTaN} and \nw{\wtFaN} runs), the same
kernel-only fit predicts power within \wtTaFitMape\% and \wtFaFitMape\% and the clock within \wtTaFitClkMape\% and
\wtFaFitClkMape\%. With the predicted clock, the throughput error is \wtTaFitTokMape\% and \wtFaFitTokMape\%, lower
than at the peak clock. The largest errors remain in MI355X mixture-of-experts
stages and in FP8 recipes, which run faster than projected.

\noindent\textbf{Serving.} Serving power is harder to predict. The fitted profile has errors of \serveTafitMape\% and \serveFafitMape\%, and
the datasheet profile \serveTaspecMape\% and \serveFaspecMape\%. With activities computed from measured throughput,
the fitted model predicts MI355X data-parallel serving within \serveFaOracleDpMape\%, but tensor-parallel runs are
still \serveFaOracleTpMape\% off, because their GPUs report full activity while they wait in small all-reduces that draw
little power. Adding serving runs to the fit lowers the held-out error to \serveTafitSMape\% and \serveFafitSMape\%.
For such replicas the planner anchors the pool to its measured power (\S\ref{sec:planner}) or predicts from its
telemetry (\S\ref{sec:eval-full}).

\subsection{Measured prefill and decode pools}
\label{sec:eval-pools}

We compare \plAPools{} measured MI325X pools with the model's projections at the default limit. The model's median power error is \plAPowErrMed\%. It projects
every decode pool near the limit, so it misses the low power of small-batch TP8 decode, and it
underestimates mixture-of-experts prefill. Measured rates are
\plARateRatioMin--\plARateRatioMax{} of the projected ones. On MI355X, decode pools run below the limit, and the
model overestimates pool power by a median \plBPowErrMed\%, mostly for TP8 decode.

The second campaign adds \wlpTaPools{} pools of \nw{\wlpTaModels} models on MI325X and \wlpFaPools{} pools of
\nw{\wlpFaModels} models on MI355X, with median power errors
of \wlpTaPowErrMed\% and \wlpFaPowErrMed\%. The rates are further off: per model, the median measured rate is
\wlpTaRateModelMin--\wlpTaRateModelMax{} and \wlpFaRateModelMin--\wlpFaRateModelMax{} of the projected one, because the
engine is slower than the projector assumes for these models.

\subsection{Measurements under lowered caps}
\label{sec:eval-lowcap}

\begin{table}[t]
\caption{vLLM pools on three GPUs (one per replica) of the MI325X host (upper rows) and the MI355X host under lowered caps: power at the default limit ($P_0$)
and lowest power held (floor), as fractions of TBP; rate relative to the default limit (in parentheses: the pool
drew more than the cap); mean rate error of the default-limit fit and the refit.}
\label{tab:lowcap}
\centering
\small
\setlength{\tabcolsep}{3.5pt}
\begin{tabular}{@{}lrrrrrrrr@{}}
\toprule
 & & \multicolumn{4}{c}{rate at cap (of TBP)} & & \multicolumn{2}{c}{error (\%)} \\
\cmidrule(lr){3-6}\cmidrule(l){8-9}
Pool & $P_0$ & 0.85 & 0.70 & 0.55 & 0.40 & floor & fit & refit \\
\midrule
Qwen3-8B prefill & 1.00 & 0.94 & 0.85 & 0.70 & 0.48 & 0.34 & 26 & 2 \\
Qwen3-8B decode & 0.97 & 0.99 & 0.90 & 0.77 & 0.58 & 0.36 & 15 & 5 \\
Qwen3-32B prefill & 1.00 & 0.96 & 0.87 & 0.71 & 0.48 & 0.35 & 27 & 3 \\
Qwen3-32B decode & 1.00 & 0.99 & 0.86 & 0.75 & (0.56) & 0.39 & 14 & 3 \\
\midrule
\multicolumn{9}{@{}l}{\emph{MI355X}} \\
Qwen3-8B prefill & 0.93 & 0.93 & 0.82 & 0.65 & 0.38 & $\le$0.30 & 9 & 3 \\
Qwen3-8B decode & 0.69 & 0.97 & 0.99 & 0.88 & 0.55 & $\le$0.30 & 11 & 4 \\
Qwen3-32B prefill & 0.97 & 0.92 & 0.80 & 0.61 & 0.36 & $\le$0.30 & 9 & 5 \\
Qwen3-32B decode & 0.78 & 1.00 & 0.96 & 0.82 & 0.48 & $\le$0.30 & 15 & 6 \\
\bottomrule
\end{tabular}
\end{table}

On the MI325X host whose limits we could change, we set caps from 0.9 to 0.25 of TBP and, separately, clock limits
on three GPUs, and reran kernels of the fitting set and prefill and decode pools of Qwen3-8B and Qwen3-32B.

\noindent\textbf{Caps and clock limits.} A cap is held down to a floor that depends on the workload
(Table~\ref{tab:lowcap}), and below the floor it has no effect. Prior measurements show that a capped MI325X lowers
its memory clock along with its core clock, does more GEMM work per joule than at full power, and keeps the memory
clock up under a core-clock limit~\cite{hanindhito2025characterizing}. Our kernels agree. At the same core clock, a clock-limited
GEMM draws more power than a capped one. A memory-bound copy is the opposite case. It loses little of its rate
under a core-clock limit and more under a cap.

\noindent\textbf{The model under caps.} The default-limit fit predicts the capped GEMM's clock and rate with errors of
\ckFitGemmClkErr\% and \ckFitGemmRateErr\%, and it declares \ckFitUnreach{} of the \ckCapsMet{} cap points that are
held unreachable. Its $\gamma$ is too low, because kernels at one limit do not determine it (\S\ref{sec:model}).
The \emph{refit} is the fit command (\S\ref{sec:model}) run on the logs of the default-limit kernels, the capped
kernels and the clock-limited kernels of our second node (below), and it sets the memory level and
the knee. Its errors for the capped GEMM are \ckRefitGemmClkErr\% and \ckRefitGemmRateErr\%
(\ckLokoGemmClkErr\% and \ckLokoGemmRateErr\% with the large GEMM left out of the capped and clock-limited runs), and it
predicts the clock of the default-limit training runs within \ckRefitTrainClk\% (default-limit fit: \ckFitTrainClk\%).
Of the \mlHeld{} caps that kernels hold on three and on eight GPUs, it calls \nw{\mlUnreach} unreachable, all at
\mlUnreachMinCap{} of TBP or below, and it misses the copy's rate by \mlCopyErr\%.

\noindent\textbf{Pools.} In Table~\ref{tab:lowcap}, decode keeps more of its rate than prefill at 0.85, 0.55 and
0.40 of TBP; at 0.70 the two Qwen3-32B pools are level. The default-limit fit misses the rates by
a mean \csFitErr\% and cannot project \nw{\csFitUnreach} of the \csPoints{} points. The refit projects every point and misses the rates by a mean \mlPoolErr\% (at most \mlPoolErrMax\%;
\mlPoolErrOld\% without the memory level and the knee). Decode at 0.70 of TBP and above comes out
\mlDecMildErr\% slow, where one level per workload is too coarse.

\noindent\textbf{Plans.} We planned the two models' \cpRows{} budget cases with each pool's measured cap response in
place of the model's. The plan serves a median \cpGainMed$\times$ (up to \cpGainMax$\times$) the goodput of the
better power-unaware policy; the uniform cap fails in \cpFwViolPct\% of cases. One cap for both pools reaches at
least \cpOneCapMin{} of this plan, so the gain comes from choosing the cap and the pool sizes together. Plans made with the refit reach a median \cpRefitRegretMed{} of the plan's goodput
(\cpRefitRegretMin{} at worst), and all of them stay within the budget and the targets. Plans made with the default-limit fit reach \cpFitRegretMed{} (\cpFitRegretMin) and
keep no gain at the median, because that fit projects low caps as unreachable and the planner falls back to
fewer GPUs.
Scaling $\gamma$ by $\pm$10\% keeps the median plan and makes \alTenInfeasPct\% of plans exceed the
budget or miss a target.

\noindent\textbf{Clock limits in place of caps.} Our second MI325X node, a cloud instance, accepts clock limits
only. With the memory and fabric clock limits at their lowest levels and the core-clock limit swept on all eight GPUs,
it reproduces, at the capped host's power, the capped GEMM's clock within \clGemmLowClkErr\% (\clGemmTopClkErr\% with those two limits at the top) and the prefill rates of both models within a mean \clPrefErr\% from \clPrefCapMax{} to
\clPrefCapMin{} of TBP. Decode agrees within \clDecDeepErrMax\% at 0.55 of TBP and below; at 0.70 and 0.85 the
nearest state we could set is \clDecMildMidMin--\clDecMildMidMax\% slower than the cap. Fitted to the default-limit kernels and this node's clock-limited
kernels, with no capped run and so the default $q_0$, it misses the capped GEMM's rate by \ckClkGemmRateErr\%, the capped copy's by
\mlCopyErrClk\% and the capped pools' by a mean \mlPoolErrClk\% (at most \mlPoolErrMaxClk\%). Its plans reach a
median \mlPlanRegretMedClk{} of the measured-response plan's goodput (\mlPlanRegretMinClk{} at worst), all within the
budget.

\subsection{Full workloads, variation, runtime control}
\label{sec:eval-full}

\begin{table}[t]
\caption{Qwen3-8B training and a tensor-parallel Qwen3-32B replica under lowered caps (MI325X host): power at the
default limit ($P_0$, of TBP), rate relative to it, and mean rate error of the projection (proj.) and of the
prediction from default-limit telemetry (telem.).}
\label{tab:full}
\centering
\small
\setlength{\tabcolsep}{3.5pt}
\begin{tabular}{@{}lrrrrrrr@{}}
\toprule
 & & \multicolumn{4}{c}{rate at cap (of TBP)} & \multicolumn{2}{c}{error (\%)} \\
\cmidrule(lr){3-6}\cmidrule(l){7-8}
Workload & $P_0$ & 0.85 & 0.70 & 0.55 & 0.40 & proj. & telem. \\
\midrule
Training, three GPUs & 0.69 & 0.96 & 0.90 & 0.80 & 0.62 & 3 & 4 \\
Training, eight GPUs & 0.81 & -- & 0.90 & 0.79 & 0.58 & 4 & 6 \\
TP4 prefill & 0.54 & 0.96 & 0.91 & 0.81 & 0.73 & 16 & 3 \\
TP4 decode & 0.61 & 1.00 & 0.99 & 0.90 & 0.78 & 7 & 4 \\
TP4 requests & 0.56 & 0.95 & 0.86 & 0.80 & 0.70 & 4 & 7 \\
TP2 prefill & 0.77 & 0.93 & 0.90 & 0.82 & 0.70 & 16 & 9 \\
TP2 decode & 0.89 & 0.99 & 0.94 & 0.81 & 0.63 & 4 & 8 \\
TP2 requests & 0.82 & 0.93 & 0.81 & 0.78 & 0.69 & 8 & 7 \\
\bottomrule
\end{tabular}
\end{table}

\noindent\textbf{GPU variation and temperature.} GPUs of one node differ in idle power and in the clock they hold
at the limit, and hotter GPUs hold lower clocks, as on other
clusters~\cite{sinha2022notall,kurzynski2025lit}. In all \fwSurvRuns{} runs on the cluster nodes (kernels, training
up to Llama-3.1-70B, serving) the throttle counters show the power limit and never temperature. Under sustained
load on the capped host, some rear GPUs reach a temperature limit before the power limit. With $R_g$
from idle and one run at 0.7 of TBP, Equation~(\ref{eq:pergpu}) names the active limit of all \nw{\fwThmStateN}
GPUs that a power or temperature limit held and predicts the thermally limited power within \fwThmErrMean\% on
average (up to \fwThmErrMax\% too high, because neighbors heat each other).

\noindent\textbf{Training.} Projected before the runs, without the memory level, from its compute and gradient-exchange phases, the capped step
time of data-parallel training is off by a mean \fwTrThreeErrMean\% on three GPUs and \fwTrEightErrMean\% on eight
(Table~\ref{tab:full}), and power by \fwTrThreePowErrMean\% and \fwTrEightPowErrMean\%. The lowered memory clock
frees power, so the core clock runs above the prediction while memory-bound work slows, and the two errors mostly
cancel in step time. The slowest GPU sets the group's pace, and the faster GPUs wait for it.

\noindent\textbf{Tensor-parallel serving and prediction from telemetry.} A Qwen3-32B replica on two or four GPUs
runs below the limit, because its GPUs wait in host-routed collectives (Table~\ref{tab:full}). The projection assumes pools near the limit and
misses the \fwTpPoints{} capped rates by a mean \fwTpProjErrMean\%. Once the workload has been run at the
default limit, its throttle counters take the place of the projection. The share of time at the power limit splits each GPU's default-limit trace into
a throttled and a low level, Equation~(\ref{eq:power}) slows both, and a synchronous group takes its slowest GPU.
Without root or lowered caps, this predicts the capped rates within \fwTpTraceErrMean\% for serving
(\fwTpTraceErrMax\% at worst, too slow at 0.4 of TBP) and \fwTrThreeTraceErrMean--\fwTrEightTraceErrMean\% for
training.

\noindent\textbf{Runtime control.} A prefill and a decode pool of four Qwen3-8B replicas each alternate between full
and light load under a GPU budget of \fwDpmBudget{} of their uncapped full-load power. From one uncapped run, the
telemetry predictor fills a table of caps per load state, and a controller moves the caps within
\fwDpmDelayMax\,s of a load change. Uncapped, the host exceeds the budget \fwDpmNoneOver\% of the time; with the
controller it never does, and a loaded pool keeps \fwDpmDynOneMin--\fwDpmDynOneMax{} of its
uncapped rate, against \fwDpmStatOneMin--\fwDpmStatOneMax{} under equal static caps.

\subsection{MI355X caps; more workloads and nodes}
\label{sec:eval-more}

\noindent\textbf{MI355X under caps.} On an MI355X host whose limits we could change, we repeated the kernel, pool,
training and tensor-parallel runs. All \mfPoolPoints{} capped pool points are held, down to 0.30 of TBP
(Table~\ref{tab:lowcap}). The profile needs no memory level here, and a clock limit is close to a
cap. The capped GEMM again does more work per joule. The default-limit fit, which our MI355X projections use, misses the capped pool rates by
a mean \mfPoolFitErr\% (up to \mfPoolFitErrMax\%) and calls \nw{\mfPoolFitUnreach} held points unreachable. The refit
misses them by \mfPoolRefitErr\% (at most \mfPoolRefitErrMax\%); with clock-limited kernels in place of capped ones
it has the same mean error and calls \nw{\mfPoolClkUnreach} points unreachable, all at 0.40 of TBP and below. Against
the measured cap responses (\mfPlanRows{} budget cases), plans made with the refit reach a median
\mfPlanRefitRegretMed{} of the measured-response plan's goodput and miss TPOT, by 3.5\%, in \mfPlanRefitMissPct\% of cases;
those made with the default-limit fit reach \mfPlanFitRegretMed, miss TPOT in \mfPlanFitMissPct\% and fall below
the better power-unaware policy in \mfPlanFitBelowPct\%.

\noindent\textbf{Full workloads on MI355X.} Data-parallel Qwen3-8B training on three and eight GPUs is
exchange-bound and runs well below the limit, so mild caps cost it little. For a Qwen3-32B replica on two or four GPUs, the default-limit power
trace predicts the capped rates within a mean \mfTpTraceErrMild\% at 0.55 of TBP and above and is up to
\mfTpTraceErrMax\% fast at 0.40.

\noindent\textbf{Training plans, deployed and measured.} For GPU budgets of \mfCbFracA, \mfCbFracB{} and
\mfCbFracC{} of the host's rated power, the planner chose how many of the eight GPUs train, each capped at its
share of the budget, from one default-limit run per GPU count. The \nw{\mfCbWl} compute-bound workloads
are Qwen3-4B, 8B and 14B with 16 to 32 micro-batches per
gradient exchange, and independent Qwen3-8B replicas. The choice is the fastest of the counts we then measured in
\nw{\mfCbBestN} of the \mfCbN{} cases. At \mfCbFracA{} and \mfCbFracB{} it is all eight GPUs, the uniform cap,
\mfCbVsFMinB--\mfCbVsFMaxA$\times$ as fast as the GPUs that fit at rated power. At \mfCbFracC{} it is seven GPUs,
\mfCbVsUMinC--\mfCbVsUMaxC$\times$ as fast as the uniform cap and \mfCbVsFMinC--\mfCbVsFMaxC$\times$ the three at
rated power, at \mfCbVsBestMinC--\mfCbVsBestMaxC{} of the rate of the best count (four to six GPUs). Every run
kept its budget. For the exchange-bound recipe above, at \nw{\mfBudN} budgets from \mfBudFracD{} to
\mfBudFracA{} of rated power, the choice was the fastest in \nw{\mfBudBestN} of them.

These plans scaled a step's compute phase as one operating point, which is up to \mfSpOldErrMax\% fast below 0.5
of TBP. The throttle counters show the phase at the power limit for only part of its time,
so after the runs we split it there into a throttled and a low level (Section~\ref{sec:eval-full}), each slowed
by Equation~(\ref{eq:power}) with the knee. With nothing fitted to them,
all \mfSpRuns{} capped training rates on this host are then predicted within a mean \mfSpErr\% (\mfSpErrMax\% at
worst). The plans re-made this way are within \mfSpPlanShort\% of the fastest count in all \mfSpPlanAll{} cases,
and at \mfCbFracC{} they train \mfSpVsUMinC--\mfSpVsUMaxC$\times$ as fast as the uniform cap.

\noindent\textbf{Training under clock limits.} On a reserved MI325X cluster node that accepts clock limits, we ran
\cwTrN{} Megatron-LM recipes (Llama, Qwen, Mixtral, DeepSeek and gpt-oss; BF16 and FP8) at four core-clock limits
from 0.62 to 0.33 of the peak. From each recipe's default-setting telemetry, the refit predicts the rate under a
core-clock limit within a mean \cwTrRateErr\% (\cwTrRateErrMax\% at worst; \cwTrPropErr\% if the rate followed the
limit). Its power is \cwTrPowErr\% low under a core-clock limit alone, and one
clock-limited run per recipe brings the other limits within \cwTrPowCalErr\%.

\noindent\textbf{More nodes.} Over RDMA, clock limits cost data-parallel Llama-3.1-8B training on two to four
such nodes what they cost one node (within a mean \cwMnVsOneMean\%), and the rate is predicted within a mean
\cwMnRdmaRateErr\%. Four-node pipelines of Mixtral-8x22B and Qwen3-235B-A22B slow as their single-node stages do,
and their rates are predicted within \cwMnPipeRateErr\%. Under a GPU budget of 0.90 of four nodes' rated power, four limited nodes run \cwMnBudGainHi$\times$ as fast as
the three that fit at the default setting (\cwMnBudGain$\times$ at 0.75 and 0.60). Chosen from the default run and
the model, the limit exceeds the 0.60 budget by \cwMnPlanOver\%; with power calibrated on one limited run, it
stays within all three.

\noindent\textbf{Serving under clock limits.} Prefill and decode pools of \cwSvModels{} models, of 7B to 397B
parameters, ran on the node's eight GPUs under such limits; \nw{\cwSvLeftOut} prefill pools of
mixture-of-experts models did not hold a steady load and are left out. Among the pools at the power limit, prefill
keeps a median \cwSvLimPrefKeep{} of its rate at 0.52 of the peak and decode \cwSvLimDecKeep. For these
\cwSvLimPools{} pools, default-setting telemetry predicts the
rate within a mean \cwSvLimRateErr\% (\cwSvLimRateErrMax\% at worst) and the power within \cwSvLimPowErr\%. The
other \nw{\cwSvLightPools} pools wait for the host and run below the limit, where
the prediction is \cwSvLightRateErr\% slow.

\subsection{Per-GPU caps}
\label{sec:eval-caps}

\begin{figure*}[t]
\centering
\includegraphics[width=\textwidth]{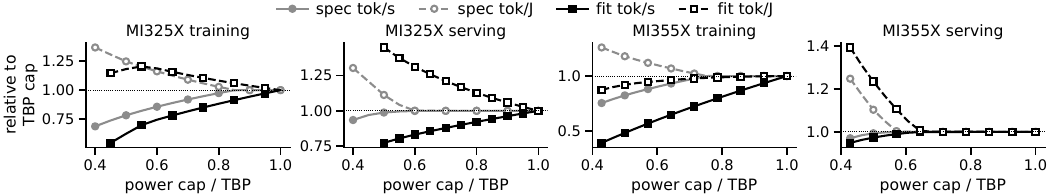}
\caption{Throughput and tokens per joule of the throughput-best configuration versus per-GPU cap, relative to the TBP
cap, under the datasheet (spec) and fitted profiles (fit; on MI325X, the refit of \S\ref{sec:eval-lowcap}), for
Qwen3-8B training and chat serving.}
\label{fig:capcurves}
\end{figure*}

We first test whether capping one GPU pays off without a site budget
(Figure~\ref{fig:capcurves}). For compute-bound work
with static power $P_s$ and clocked power $D$ at peak clock, the energy per unit of work is lowest below the peak
clock only if $P_s<(\gamma-1)D$, so the answer depends on $\gamma$, which default-limit telemetry leaves open.

\noindent\textbf{Training follows the calibration.} With the datasheet profile, the tuner finds the best
tokens per joule for training at the lowest cap it tries, and promises a median gain of \sttrainTaspecppwdobjMed\%
and \sttrainFaspecppwdobjMed\%. With the default-limit fits, the best tokens per joule is at TBP for every recipe on
both GPUs. The MI325X refit reverses the sign ($\ltRefitTpjSevenPct$\% at 0.7 of TBP against
$\ltFitTpjSevenPct$\%), as the capped GEMM does (\S\ref{sec:eval-lowcap}). Its best cap is \sttrainTafitppwcapfracMed{} of TBP, above the lowest it can project, with
\sttrainTafitppwdobjMed\% more tokens per joule
and a throughput change of $\sttrainTafitppwdperfMed$\%. This gain is in GPU energy. With the node's power counted,
the best cap is \sttrainTafitppwnodecapfracMed{} of TBP and the gain \sttrainTafitppwnodedobjMed\%. For MI355X the
figure uses the default-limit fit; the capped GEMM there also does more work per joule (\S\ref{sec:eval-more}).

\noindent\textbf{Serving gains under every profile.} Capping serving GPUs raises tokens per joule by a median
\stserveTafitppwdobjMed\% on MI325X and \stserveFafitppwdobjMed\% on MI355X (\stserveTafitppwnodedobjMed\% and
\stserveFafitppwnodedobjMed\% with node power), while throughput changes by $\stserveTafitppwdperfMed$\% and
$\stserveFafitppwdperfMed$\%. The measured pools gain \csPrefSEffMax--\csDecSEffMax\%
(Table~\ref{tab:lowcap}).

\noindent\textbf{Per GPU, configuration and cap are independent.} In all but \nw{\cvGpuOutliers} of \cvGpuRuns{} runs,
tuning for throughput at TBP and then lowering the cap loses at most \cvGpuRestTpsLoss\% of throughput or tokens per
joule compared with tuning at that cap.
\subsection{Planning under a site budget}
\label{sec:eval-budget}

\begin{figure*}[t]
\centering
\includegraphics[width=\textwidth]{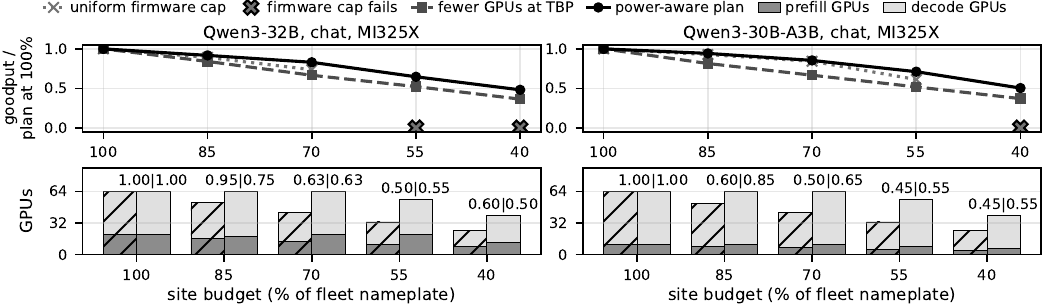}
\caption{A 64-GPU MI325X fleet under a site budget, projected with the refit. Top:
goodput relative to the plan at full budget. Bottom: prefill and decode GPUs for fewer-at-TBP (left, hatched) and the
plan (right), with the plan's prefill $|$ decode caps as fractions of TBP.}
\label{fig:budget}
\end{figure*}

\begin{table}[t]
\caption{Serving under a site budget, median over \wlModels{} models and four scenarios. FW viol.: share of cases
where the firmware-capped deployment fails. Shift, Split, Plan: goodput over the better power-unaware policy with
per-pool caps, replica counts and configurations chosen (--: none works).}
\label{tab:budget}
\centering
\small
\setlength{\tabcolsep}{4pt}
\begin{tabular}{@{}ll rrrr@{}}
\toprule
GPU & Budget & FW viol. & Shift & Split & Plan \\
\midrule
MI355X & 85\% & 0\% & 1.01 & 1.01 & 1.01 \\
MI355X & 70\% & 2\% & 1.02 & 1.04 & 1.04 \\
MI355X & 55\% & 12\% & 1.01 & 1.21 & 1.23 \\
MI355X & 40\% & 100\% & -- & 1.76 & 1.84 \\
MI325X & 85\% & 22\% & 1.00 & 1.01 & 1.02 \\
MI325X & 70\% & 37\% & 1.01 & 1.04 & 1.06 \\
MI325X & 55\% & 88\% & 1.01 & 1.25 & 1.31 \\
MI325X & 40\% & 100\% & -- & 1.29 & 1.30 \\
\bottomrule
\end{tabular}
\end{table}

\noindent\textbf{The firmware cap fails.} Below nameplate, the firmware-capped deployment fails in \bsFwViolPct\% of
the \bsBudgets{} serving cases: \bsFwViolA\% at 85\% of nameplate, \bsFwViolC\% at 55\% and \bsFwViolD\% at 40\%
(Table~\ref{tab:budget}). In \bsFwViolTpotPct\% of the failures it misses TPOT: the throughput tuner picks the
largest decode batch that meets TPOT at full power, and a uniform cap slows the decode GPUs past the target. In the
rest, the cap is below the lowest power at which the model can run a pool, so the fleet exceeds the budget. At 40\%
of nameplate, an MI325X fleet needs a uniform cap below the floors of the pools we measured
(Table~\ref{tab:lowcap}). Fewer GPUs at full power always works,
but it runs prefill and decode GPUs alike at TBP.

\noindent\textbf{The plan.} We compare each plan with the better of the two power-unaware policies. It
serves a median \bsGainMed$\times$ their goodput (Figure~\ref{fig:budget} \& Table~\ref{tab:budget}). The median gain is \bsGainMedA$\times$ at 85\% of nameplate,
\bsGainMedB$\times$ at 70\%, \bsGainMedC$\times$ at 55\% and \bsGainMedD$\times$ at 40\%, and the maximum is
\bsGainMax$\times$.

\begin{table}[t]
\caption{Per model: median goodput of the plan over the better power-unaware policy at budgets of 40--85\% of
nameplate, projected (Plan) and anchored to measured pools (Anch.; --: no anchors; n.f.: no feasible measured configuration), and share of cases where the firmware cap fails (FW, \%).}
\label{tab:models}
\centering
\small
\setlength{\tabcolsep}{4pt}
\begin{tabular}{@{}lrrrrrr@{}}
\toprule
 & \multicolumn{3}{c}{MI325X} & \multicolumn{3}{c}{MI355X} \\
\cmidrule(lr){2-4}\cmidrule(l){5-7}
Model & Plan & Anch. & FW & Plan & Anch. & FW \\
\midrule
Llama-3.1-8B & 1.08 & 1.09 & 44 & 1.31 & 1.22 & 25 \\
Qwen3-14B & 1.09 & 1.10 & 56 & 1.35 & 1.07 & 25 \\
Qwen3-30B-A3B & 1.05 & 1.31 & 38 & 1.40 & 1.02 & 25 \\
Qwen3-32B & 1.17 & 1.22 & 69 & 1.19 & 1.02 & 31 \\
Qwen3.6-35B-A3B & 1.17 & 1.00 & 50 & 1.35 & 1.00 & 31 \\
Llama-3.1-70B & 1.17 & -- & 83 & 1.30 & -- & 42 \\
gpt-oss-120b & 1.12 & 1.21 & 56 & 1.34 & 1.11 & 25 \\
MiniMax-M3 & 1.30 & -- & 56 & 1.15 & n.f. & 31 \\
DeepSeek-V4-Flash & 1.28 & 1.35 & 62 & 1.00 & 1.52 & 31 \\
Qwen3.5-397B-A17B & 1.22 & 1.08 & 75 & 1.03 & 1.02 & 25 \\
GLM-5.2 & 1.31 & -- & 75 & 1.00 & 1.18 & 31 \\
DeepSeek-V4-Pro & 1.20 & n.f. & 88 & 1.00 & 1.63 & 25 \\
Kimi-K3 & 1.31 & -- & 50 & 1.12 & -- & 25 \\
\bottomrule
\end{tabular}
\end{table}

\noindent\textbf{Across models.} Table~\ref{tab:models} splits the result by model. On MI325X, the plan gains for
every model, with medians of \wlTaMedMin--\wlTaMedMax$\times$. On MI355X, the medians are
\wlFaMedMin--\wlFaMedMax$\times$, and \nw{\wlFaNoGain} of the largest models gain nothing at the median. These models
have few configurations, and their uncapped fleets are projected to draw less than budgets of 85\% and 70\%
allow, so those budgets do not bind. Power-aware planning pays where the budget binds and the planner has
configurations to choose from.

\noindent\textbf{Where the gain comes from.} Setting separate caps for the two pools of the firmware deployment (Shift)
gains almost nothing at the median (\bsShiftMed$\times$), because with replica counts fixed, power taken from one pool
cannot be used elsewhere. Choosing replica counts too (Split) gives \bsSplitMed$\times$, and configurations give the rest.

\noindent\textbf{Against a single-cap plan.} A stronger baseline is power-aware but uses one cap for all GPUs. It
keeps the throughput-tuned configurations and chooses the cap and the replica counts together, as Ardestani et al.\
do for a whole site~\cite{ardestani2026provisioning}. It reaches \bsUniMed$\times$ the goodput of the better
power-unaware policy, at a median cap of \bsUniCapMed{} of TBP. Our plan serves a median \bsPlanVsUniMed$\times$ its
goodput (up to \bsPlanVsUniMax$\times$) and wins in \bsPlanVsUniWinPct\% of budget cases. Most of this margin comes from
choosing configurations: limited to one cap for all GPUs, our plan keeps a median \bsPlanUniVsPlanMed{} of its goodput
(\bsPlanUniVsPlanMin{} at worst), as it does with measured cap responses (\S\ref{sec:eval-lowcap}). The plan picks
the tuner's configurations at full budget but different ones in \bsCfgChangedPct\% of budget cases, which rarely
happens per GPU (\S\ref{sec:eval-caps}). Its median caps are \bsPcapMed{} of TBP for prefill and \bsDcapMed{} for
decode, and decode gets the lower cap in \bsDecodeLowerPct\% of cases.

\noindent\textbf{GPU count, objective and sensitivity.} If the fleet size is not fixed, the plan at full budget
deploys a median \bsFreeGpusMed$\times$ as many GPUs at lower caps and serves \bsFreeGainMed$\times$ the goodput. A
plan for tokens per dollar uses only \bsTpdFreeGpusMed$\times$ the fleet, because GPU-hours dominate cost at our
prices, and a plan for tokens per joule gains \bsTpjGainMed\% of them for \bsTpjCostMed\% of goodput. We varied the fleet size (16, 64 and 256 GPUs), scaled every TPOT target by 0.8 or
1.25, and removed or doubled host, NIC and switch power. The median gain stays between \sensGainMin{} and
\sensGainMax$\times$, and the median plan caps move by at most \sensCapMove{} of TBP. Locking both pools' clocks
instead of capping them reaches a median \rvLockMed{} of the capped plan's goodput under a budget, and locking
prefill while capping decode, as Kim et al.\ do at run time~\cite{kim2026phasedecoupled}, \rvHybridMed.
With the TTFT target applied to the 99th percentile of the M/D/1 time in the prefill pool (\tpRows{} MI325X budget
cases), the plan keeps a median \tpKeepMed{} of its goodput. It gains \tpGainTailMed$\times$ over the better
power-unaware policy (\tpGainMeanMed$\times$ with the mean). Held to that target, a plan made for the mean reaches \tpNaiveMed{} of
the goodput of a plan made for it.

\noindent\textbf{Planning with an uncalibrated model.} We plan every serving case with the datasheet profile and
evaluate the chosen deployment with the calibrated one. The datasheet profile expects caps to cost little, so it
picks low caps that slow the GPUs more than it expects or cannot be held. Its plans reach a median
\rpspecfitRegretMed{} of the calibrated plan's goodput (\rpspecfitRegretFullMed{} at full budget,
\rpspecfitRegretBudgetMed{} under a budget). They miss a target or exceed the budget in \rpspecfitInfeasPct\% of
cases and do worse than the better power-unaware policy in \rpspecfitBelowBasePct\% of budget cases
(\rvPriorBelowMin--\rvPriorBelowMax\% with $\gamma$ of 2 or 3 or idle power of 0.10 or 0.20 of TBP). For a new GPU without telemetry, fewer GPUs at TBP is the safe policy.

\noindent\textbf{Planning with measured pools.} We repeated the study with the model anchored to the measured pools
(\S\ref{sec:planner}) and only the measured configurations allowed, for \nw{\wlTaAnchModels} models on MI325X and
\nw{\wlFaAnchModels} on MI355X (Table~\ref{tab:models}). On MI325X, the anchored plan beats the better power-unaware
policy by a median \wlTaAnchGainMed$\times$ (\wlTaAnchModelMin--\wlTaAnchModelMax$\times$ per model). On MI355X,
the uniform cap fails in only \wlFaAnchFwViolPct\% of the anchored cases, and the anchored plan gains
\wlFaAnchGainMed$\times$ (\wlFaAnchGainD$\times$ at 40\%). To measure the cost of not anchoring, we evaluate the plan made with the unanchored model in the
anchored model. It fails in \wlTaAnchMissPct\% and \wlFaAnchMissPct\% of budget cases, because of rate errors. A plan close to a latency target
inherits every rate error, so anchors must measure throughput as well as power.

\noindent\textbf{Training.} The whole job runs at one cap, and the plan keeps the
tuner's configuration in \btCfgSamePct\% of cases. The remaining decision trades node count against cap. The
uniform firmware cap beats fewer GPUs at TBP in \btFwBeatsFewerPct\% of the budgets where the model can project it. In \btFwInfeasPct\% of cases it is below the lowest cap the model
can project. Choosing the node
count and cap together gives a median \btGainMed$\times$ the throughput of the better policy and up to
\btGainMax$\times$, with a median cap of \btCapMedFa{} of TBP on MI355X and \btCapMedTa{} on MI325X. The gains are
small because the phases that dominate a training step are compute-bound, so no part of the job can give up power cheaply.
\subsection{A measured deployment under a budget}
\label{sec:eval-e2e}

\begin{table}[t]
\caption{Eight MI325X GPUs serving Qwen3-8B under a GPU power budget (fraction of rated power), measured. Goodput
is relative to the tuned deployment at full budget; italics: TPOT of a deployment that missed it. FW: uniform cap;
One cap: plan with a single cap; Pred.: predicted goodput; P+D, caps: the plan's prefill and decode GPUs and
caps (of TBP); Gain: plan over the better of FW and Fewer.}
\label{tab:e2e}
\centering
\small
\setlength{\tabcolsep}{2.4pt}
\begin{tabular}{@{}ll rrrr r cc r@{}}
\toprule
 & & \multicolumn{4}{c}{Measured goodput} & & \multicolumn{2}{c}{Plan} & \\
\cmidrule(lr){3-6}\cmidrule(lr){8-9}
Scenario & Budget & FW & Fewer & One cap & Plan & Pred. & P+D & caps & Gain \\
\midrule
Interactive & 0.70 & \emph{20.1\,ms} & 0.60 & 0.95 & 0.94 & 0.88 & 3+5 & 0.60\,$|$\,0.75 & 1.56$\times$ \\
 & 0.55 & \emph{22.2\,ms} & 0.52 & 0.60 & 0.76 & 0.70 & 2+4 & 0.70\,$|$\,0.75 & 1.46$\times$ \\
 & 0.40 & \emph{29.7\,ms} & 0.40 & 0.40 & 0.51 & 0.45 & 1+3 & 0.95\,$|$\,0.75 & 1.29$\times$ \\
\addlinespace
Chat & 0.70 & 0.84 & 0.67 & 0.84 & 0.90 & 0.88 & 2+6 & 0.55\,$|$\,0.75 & 1.07$\times$ \\
 & 0.55 & 0.76 & 0.51 & 0.76 & 0.76 & 0.71 & 2+6 & 0.55\,$|$\,0.55 & 1.00$\times$ \\
 & 0.40 & \emph{52.0\,ms} & 0.34 & 0.53 & 0.59 & 0.55 & 1+5 & 0.70\,$|$\,0.50 & 1.76$\times$ \\
\bottomrule
\end{tabular}
\end{table}

We ran the policies of \S\ref{sec:planner} on the capped host (\S\ref{sec:method}) for the interactive and chat
scenarios, at GPU budgets of 0.70, 0.55 and 0.40 of rated power. The planner had the two pools' anchors at the default limit and an earlier refit with one exponent and no memory
level (\S\ref{sec:eval-lowcap}). We fixed its plans before the first capped run of this setup and measured each
deployment \eeRunsAdv. Replanned with the refit, \erSame{} of the \erCases{} plans are the same deployments and the
sixth has equal predicted goodput. Table~\ref{tab:e2e} reports means; between runs, throughput differs by at most
\eeSpreadMax\%.

\noindent\textbf{Policies.} The uniform cap misses TPOT in \eeFwFail{} of the \eeCases{} cases: at every budget in
the interactive scenario and at 0.40 in chat. At 0.70 it sits at the edge of the target (\eeFwTpotIA\,ms against
20\,ms); counted as meeting it, it would serve \eeFwEdgeKeep{} of the full-budget goodput, and the plan
\eeFwEdgeGain$\times$ as much. At 0.40 the uniform cap is no longer held, and in chat the GPUs exceed the budget by
\eeFwOverPct\%. The plan meets both targets in all \eeCases{} cases,
and its GPUs draw \eePlanPowMin--\eePlanPowMax{} of the budget on average. Against the better power-unaware policy it serves
\eeGainIA$\times$, \eeGainIB$\times$ and \eeGainIC$\times$ the goodput in the interactive scenario and
\eeGainCA$\times$ and \eeGainCC$\times$ in chat at 0.70 and 0.40. At 0.55 in chat the plan is the uniform cap. With
eight GPUs the fewer-GPUs policy is coarse, because watts too few for one more GPU stay unused. If we credit
that policy with the unused power pro rata, the plan's gain is still \eeProMin--\eeProMax$\times$ in those
\eeGainN{} cases.

\noindent\textbf{One cap or two.} A plan limited to one cap for all GPUs reaches \eeOneCapMin--\eeOneCapMax{} of
the plan's goodput (median \eeOneCapMed). The second cap matters more here than in the 64-GPU projections
(\S\ref{sec:eval-budget}), because it spends the watts that are too few for another GPU.

\noindent\textbf{Predictions.} The model predicted which of the \eeFwN{} uniform caps fail. Over the \eeSteps{}
distinct deployments, measured TPOT is within \eeTpotErrMed\% of the prediction at the median (\eeTpotErrMax\% at
worst) and below it in \eeTpotSlowN{}, so the earlier refit errs on the slow side. Measured goodput is within \eePredErrMed\% of the prediction at
the median and at or above it in \eePredLowN{} of \eePredN{} deployments. The 99th percentile of TTFT also met the target in \tlPlanPNineNineOkWord{} of the \eeCases{} plans. In the
interactive plan at 0.40, whose prefill pool ran at a utilization of 0.9, it was \tlPlanPNineNineMax$\times$ the
target. With the prompt stream held for 10 minutes in place of 40\,s, the \eeSoakPlanN{} plans kept their goodput
within \eeSoakCoolDevMax\%, and fewer GPUs at full power in chat lost \eeSoakHotDevMax\%, as a rear GPU reached a
temperature limit.
\subsection{Kernels: when energy is a separate objective}
\label{sec:char}

Burst timing ranks the 29 variants of each shape like sustained timing (Kendall's $\tau$ of \tauMinA{}--\tauMaxA{}
on MI325X and \tauMinB{}--\tauMaxB{} on MI355X), because the power limiter reacts within a burst. A
campaign that optimizes speed therefore goes wrong only on kernels for which speed is the wrong objective, and which
those are depends on the GPU. On MI325X, every variant of all \nSpecA{} shapes
ran at the power limit. Energy per call is then proportional to time, and the fastest variant uses
the least energy. On MI355X, many variants stay below the limit, and the
fastest variant uses more than 2\% extra energy for \nw{\nGapB} of \nSpecB{} shapes (decode GEMMs, an
RMSNorm and attention, up to 16.2\%).
The regime predicted from datasheet specifications matches the
measured regime for \regAgreeA{} of \regTotalA{} shapes on MI325X and \regAgreeB{} of \regTotalB{} on MI355X; the
three mismatches are RMSNorms predicted below the limit, the safe direction.

\subsection{Live power-aware kernel campaigns}
\label{sec:eval-kernels}

\noindent\textbf{Setup.} We ran eight 3-hour campaigns at once on one eight-GPU MI355X node, one per GPU. The
kernels come from the serving projection of a deployed
open-weight mixture-of-experts model: the attention output GEMM at decode batch 64,
the fused residual add and RMSNorm at 64 tokens, and the QKV GEMM at an 8192-token prefill. The arms differ in the ceiling (analyst or model) and in the objective (time or the brief's).
The brief chose EDP for the decode GEMM and the norm, which are memory-bound and below the limit, and sustained time
for the power-capped prefill GEMM, as Section~\ref{sec:char} measured.

\noindent\textbf{Ceiling.} With the model ceiling in place of the analyst session, the first agent edit came
\campSavedEditGemm{} minutes earlier for the decode GEMM and \campSavedEditNorm{} minutes earlier for the norm.
Final speed is similar with both ceilings (\cOMoGain{}$\times$ and \cOAnGain{}$\times$ for the decode GEMM). For the
norm, which moves few bytes, the model's ceiling is 20 times lower than the analyst's and gives the agent no
signal; a fixed cost per call measured by the operator closes this gap.

\noindent\textbf{Energy of the resulting kernels.}\label{sec:eval-energy}
We re-measured each arm's final kernel, the library kernel and the earlier speed-only output projection, sustained
for 20\,s with rotated inputs and all eight GPUs loaded (Table~\ref{tab:energy}, medians of three repetitions). Time
and energy vary by less than 5\% across repetitions, except the energy of the power-brief decode GEMM
(\eOPowerSpread{}\%).

\begin{table}[t]
\caption{Final kernels re-measured on MI355X with rotated inputs, sustained. Time, board power, energy per call,
and energy--delay product, each relative to the library kernel. Bold: the campaign given the power brief.}
\label{tab:energy}
\centering
\small
\setlength{\tabcolsep}{3.5pt}
\begin{tabular}{@{}ll rrrr@{}}
\toprule
Kernel & Variant & Time & Power & Energy & EDP \\
\midrule
Decode GEMM & library & 1.00 & 1.00 & 1.00 & 1.00 \\
 & earlier speed-only & 0.68 & 1.38 & 0.94 & 0.64 \\
 & analyst ceiling & 0.77 & 1.47 & 1.14 & 0.87 \\
 & model ceiling & 0.77 & 1.51 & 1.16 & 0.89 \\
 & \textbf{model, power brief} & 0.85 & 0.91 & 0.78 & 0.66 \\
\addlinespace
Add+RMSNorm & library & 1.00 & 1.00 & 1.00 & 1.00 \\
 & earlier speed-only & 0.46 & 1.08 & 0.49 & 0.22 \\
 & analyst ceiling & 0.28 & 1.18 & 0.33 & 0.09 \\
 & model ceiling & 0.28 & 1.19 & 0.33 & 0.09 \\
 & \textbf{model, power brief} & 0.26 & 1.17 & 0.31 & 0.08 \\
\addlinespace
Prefill GEMM & library & 1.00 & 1.00 & 1.00 & 1.00 \\
 & model ceiling & 0.98 & 1.00 & 0.98 & 0.96 \\
 & \textbf{model, power brief} & 1.01 & 0.99 & 1.00 & 1.01 \\
\bottomrule
\end{tabular}
\end{table}

\paragraph{Decode GEMM} Both time-objective arms reached \tOSpeedLibX{}$\times$ the library's speed, as their
campaigns reported. They did so by drawing more power than the library (Table~\ref{tab:energy}), so they use
\eOSpeedLibPct{}\% \emph{more} energy per call than the kernel they replace. The arm with the power brief optimized
EDP and kept
a kernel that draws less power than the library. It is \tODecLibX{}$\times$ faster than the library and uses \eODecLibPct{}\% less
energy. It \campPowerHeadline{}, for \edpOPowerPct{}\% lower EDP.

\paragraph{Norm and prefill GEMM} All three norm kernels are \tNormLibX{}$\times$ faster than the library and use
\eNormLibX{}$\times$ less energy per call, far below the power limit. There, EDP
and time agree, and the EDP arm produced the best kernel on every metric. Both prefill GEMM kernels are within
\pfDevPct{}\% of the library's in time and energy.

\noindent\textbf{Generated kernels in the plan.}
As an upper bound, we apply each kernel's measured ratios (\S\ref{sec:planner}) to all decode matrix work of the
MI355X plans. The power-aware kernel (0.85$\times$ the time, lower power) then raises goodput by a median
\bsKKpowMed$\times$, and the speed-only kernel (0.77$\times$ the time, higher power) by \bsKKspdMed$\times$. Against
the speed-only kernel, the power-aware one changes the plan's goodput by $\bsKPowVsSpdFull$\% at full budget, where
extra power costs nothing, and by $\bsKPowVsSpdB$\%, $\bsKPowVsSpdC$\% and
$\bsKPowVsSpdD$\% at 70\%, 55\% and 40\% of nameplate.

\section{Lessons and Limitations}
\label{sec:lessons}

\paragraph{Lessons.} The projection model's power estimate is what lets the planner choose the deployment under the
budget, and the power manager enforces the caps. On one GPU, tuning for speed and applying the cap afterward loses
at most about 1\% of throughput or tokens per joule. Under a site budget, the gain comes from choosing replica
counts, GPU count, and configuration together with the caps. Fit the model on kernels run under a cap or a clock
limit before using it to set caps. Anchor each pool to its measured rate and power, because new models miss the
projected tokens per second by more than the projected power. Cap a pool, or limit all three clocks (core, memory
and fabric), instead of the core clock alone.

\paragraph{Limitations and future work.} We evaluated the GPUs of one vendor. The method needs only a
power limit that can be set and telemetry of power, clock and activity. The calibration kernels measure how a
GPU responds to a cap, and the two GPUs studied here already respond differently. Where decode runs below the limit
and a cap is inert~\cite{ma2026illusion}, as MI355X decode does, the planner provisions that pool at its draw or
below and spends the freed watts elsewhere, and it can plan with clock limits (\S\ref{sec:eval-budget}).
Calibrating the model and measuring its plans on other vendors' GPUs is future work.

\section{Related Work}
\label{sec:related}

\paragraph{GPU power models.} GPUWattch~\cite{leng2013gpuwattch} and AccelWattch~\cite{kandiah2021accelwattch}
estimate power from simulated microarchitectural activity, DVFS models from counters~\cite{guerreiro2018}, and
EnergAIzer from analytical module utilizations~\cite{lee2026energaizer}. Our model takes projected phases and datasheet
quantities as input and also predicts the clock under a cap. MFU-based models~\cite{vidurenergy} omit DVFS, and MFU tracks
power only within one device and precision~\cite{enskat2026mfu}. Afzal et al.\ fit a piecewise power--frequency
model on other GPUs and find a cap less effective than a frequency limit~\cite{afzal2026sweetspots}; on MI325X
the cap was the more efficient control for compute-bound work, because it also lowers the memory
clock~\cite{hanindhito2025characterizing} (\S\ref{sec:eval-lowcap}).

\paragraph{Power and energy in LLM systems.} Zeus~\cite{you2023zeus} and Perseus~\cite{chung2024perseus} tune
training clocks and limits. DynamoLLM~\cite{stojkovic2025dynamollm} reconfigures serving at run time and
throttLL'eM~\cite{kakolyris2025throttllem} throttles it; POLCA~\cite{patel2024characterizing} finds oversubscription headroom;
ML.ENERGY~\cite{chung2025mlenergy} measures time--energy frontiers, and the Joule Point is a static energy-optimal
cap~\cite{apartsin2026joule}. Kim et al.\ window prefill clocks and cap decode at run
time~\cite{kim2026phasedecoupled}, Festina sets operating points for serverless serving~\cite{wang2026festina}, and nvPAX allocates power down a
distribution hierarchy~\cite{sivan2026nvpax}. These
systems act on running deployments; our plan's pool sizes and caps are their starting point and limits
(\S\ref{sec:eval-full}).

\paragraph{Performance projection and planning.} Calculon~\cite{isaev2023calculon} and Vidur~\cite{agrawal2024vidur}
project training and serving performance, and open-source projectors~\cite{primusproj,inferasim} combine
measurement and simulation. Ardestani et al.\ pick one GPU power limit below TDP so
more GPUs fit a 100\,MW site~\cite{ardestani2026provisioning}. RAPID moves GPUs between prefill and decode and
changes their caps within an AMD Instinct\texttrademark{} MI300X node at run time~\cite{jiang2026rapid}. Yan et al.\ size prefill and decode
pools for a power budget without caps~\cite{yan2026analytical}, and SARA under a cost budget with quantile
targets~\cite{liu2026sara}, which could replace our mean-TTFT rule.

\paragraph{Energy-aware tuning and kernel agents.} Energy- and time-optimal configurations differ in
autotuning~\cite{anzt2015experiences,schoonhoven2022going,vanwerkhoven2019kernel,zhang2024automating}, usually at locked
clocks; SYnergy~\cite{fan2023synergy} and kernel DVFS~\cite{spaan2026reducing} change the clock instead. At
the power limit, runtime follows energy~\cite{kim2026power,liu2026joule,kuruppu2026demystifying}, and on AMD
Instinct\texttrademark{} GPUs power excursions and DVFS strongly affect
performance~\cite{jain2026pacer,kurzynski2025chopper,kurzynski2025lit,hanindhito2025characterizing}.
Kernel agents and benchmarks~\cite{ouyang2025kernelbench,lange2025aicuda,wang2025geak,amd2025geakv2,baronio2025kevin,li2025cudal1,wei2025astra,dong2026stark,zhang2025cudaforge,brodsky2026kernelforge,novikov2025alphaevolve}
optimize speed; KernelPro~\cite{gai2026kernelpro} breaks speed ties with a counter-based energy proxy. We derive the
objective from the projection and measure it under the real limit as published
guidance advises~\cite{hoefler2015scientific,yang2024parttime,mcdaniel2026finegrained,singhania2025fingrav,gregersen2024input}.

\section{Conclusion}

We showed that a model combining hardware specifications, workload phase durations, and activity profiles can predict GPU power draw and clock speeds under a power cap. A few minutes of telemetry, including kernel runs under reduced power caps or clock limits, suffice to calibrate the model. A capacity planner then uses those predictions to select deployment configurations, allocate GPUs across prefill and decode pools, and set power caps within a site budget. The same model guides when kernel generation should explicitly account for energy consumption. In our evaluation, deployments planned in advance met latency targets that uniform power capping missed.

\noindent\textbf{Artifacts.} The model, fit and planner extend two open-source projectors~\cite{primusproj,inferasim}.
The fit makes a profile from operator telemetry.

\section*{Acknowledgments}
LLM agents generate the kernels studied, as described. An AI assistant
helped with the writing, the analysis scripts and the planner. The authors take full responsibility for the content.
AMD, AMD Instinct\texttrademark{}, ROCm and combinations thereof are trademarks of Advanced Micro Devices, Inc.

\end{document}